%% file: main.tex
\PassOptionsToPackage{table,x11names}{xcolor}
\documentclass[11pt, a4paper]{thuc3i}
\usepackage[sort&compress]{natbib}
\input{template-style}
\input{content-config}
\input{layout-config}
\ifdefined\XeTeXversion
  \microtypesetup{tracking=false}
\fi

\newcommand{\paperrunningtitle}{TFM as Policy}
\setheadertext{\paperrunningtitle}
\title{TFM as Policy: Learning to Act in Context \\with Tabular Foundation Models}

\renewcommand\Affilfont{\normalfont\fontsize{9}{10}\selectfont}
\makeatletter
\renewcommand\AB@affilsepx{\\\Affilfont}
\makeatother
\author[1,2,*]{\mbox{Xiao-Wen Yang}}
\author[1,3,*]{\mbox{Jin Ye}}
\author[1,3]{\mbox{Miao Zhou}}
\author[1,4]{\mbox{Bei-Ning Ruan}}
\author[1,3]{\mbox{Peng-Yu Hua}}
\author[1,3]{\mbox{Ya-Jie Li}}
\author[1,3]{\mbox{Bo-Wen Shi}}
\author[1,3]{\mbox{Yu-Feng Li}}
\author[1,3,\ddag]{\mbox{Lan-Zhe Guo}}
\affil[1]{National Key Laboratory for Novel Software Technology, Nanjing University, China}
\affil[2]{School of Artificial Intelligence, Nanjing University, China}
\affil[3]{School of Intelligence Science and Technology, Nanjing University, China}
\affil[4]{School of Mathematics, Nanjing University, China}

\newcommand{\projectpageurl}{https://tenofhearts.github.io/TFM-as-Policy-pages/}
\newcommand{\projectpagelabel}{TFM-as-Policy}
\newcommand{\projectpagelink}{%
  \ifdefempty{\projectpageurl}{%
    \textcolor{darkblue}{\projectpagelabel\ (link pending)}%
  }{%
    \href{\projectpageurl}{\projectpagelabel}%
  }%
}
\role{%
  \textsuperscript{*}\textbf{Equal Contribution}\quad
  \textsuperscript{\ddag}\textbf{Project Leader}%
}
\resource{}{%
  \faEnvelope[regular]~\href{mailto:guolz@lamda.nju.edu.cn}{%
    \textcolor{darkblue}{\texttt{guolz@lamda.nju.edu.cn}}}%
  \quad
  \faGlobe~\projectpagelink
}

\providecommand{\abscontent}{}
\fancypagestyle{titlewithoutdate}[firststyle]{\fancyhead[R]{}}

\begin{document}
\maketitle
\thispagestyle{titlewithoutdate}

\vspace{-5pt}
\begin{abstractenv}
  \input{tex/000_abstract}

\end{abstractenv}

\input{tex/title_demos}
\clearpage


\input{tex/001_introduction}
\input{tex/002_preliminaries}
\input{tex/003_method}
\experimentfloatspacing
\input{tex/004_experiments}
\input{tex/002_related_work}
\Needspace{0.4\textheight}
\input{tex/005_conclusion}

\begingroup
\fontsize{10}{11}\selectfont
\setlength{\bibsep}{1.5pt}
\bibliography{main}
\endgroup

\clearpage
\appendix
\input{tex/00x_appendix}
\end{document}

%% file: template-style.tex
\usepackage{hyperref}       %
\usepackage{url}            %
\usepackage{tabularx}
\usepackage{makecell}
\usepackage{array,ragged2e,booktabs}
\newcolumntype{P}[1]{>{\RaggedRight\arraybackslash}p{#1}}
\usepackage{longtable}
\usepackage{amsfonts}       %
\usepackage{amsthm}         %

\usepackage{nicefrac}       %
\usepackage{microtype}      %
\usepackage{xcolor}         %

\usepackage{algorithm}
\usepackage{algorithmicx}
\usepackage{algpseudocode}

\definecolor{darkblue}{rgb}{0, 0, 0.5}
\hypersetup{colorlinks=true, citecolor=darkblue, linkcolor=darkblue, urlcolor=darkblue}

\usepackage{xurl}

\usepackage{soul}
\usepackage{amsmath}
\usepackage{subcaption}
\usepackage{graphicx}
\usepackage{amsmath,mathtools}
\usepackage{pifont}
\usepackage{tocloft}

\usepackage{colortbl}
\usepackage{wrapfig}
\usepackage{xspace}
\usepackage{multirow}
\usepackage{enumitem}

\usepackage{pifont}
\usepackage{listings}
\usepackage{fontawesome5} 

\usepackage{wrapfig}
\usepackage{caption}

\usepackage{makecell}

\usepackage{tabularx}
\usepackage{afterpage}

\usepackage[edges]{forest}
\usepackage[normalem]{ulem}
\usepackage{caption}
\usepackage{bbding}
\usepackage[most,skins,theorems]{tcolorbox}
\usepackage{longtable}
\usepackage{booktabs}
\usepackage{multirow}
\usepackage{hyperref}
\usepackage{array}

\usepackage[framemethod=tikz]{mdframed}
\definecolor{bgblue}{RGB}{245,243,253}
\definecolor{ttblue}{RGB}{91,194,224}

\mdfdefinestyle{mystyle}{%
  rightline=true,
  innerleftmargin=10,
  innerrightmargin=10,
  outerlinewidth=3pt,
  topline=false,
  rightline=true,
  bottomline=false,
  skipabove=\topsep,
  skipbelow=\topsep
}

\newtcolorbox{myboxi}[1][]{
  breakable,
  title=#1,
  colback=red!5,
  colbacktitle=red!5,
  coltitle=black,
  fonttitle=\bfseries,
  bottomrule=0pt,
  toprule=0pt,
  leftrule=2pt,
  rightrule=2pt,
  titlerule=0pt,
  arc=0pt,
  outer arc=0pt,
  colframe=red,
}

\newtcolorbox{myboxnote}[1][]{
  breakable,
  title=#1,
  colback=orange!0,
  colbacktitle=orange!0,
  coltitle=black,
  fonttitle=\bfseries,
  bottomrule=0pt,
  toprule=0pt,
  leftrule=2pt,
  rightrule=2pt,
  titlerule=0pt,
  arc=0pt,
  outer arc=0pt,
  colframe=orange,
}

\usepackage{epigraph}

\newtcolorbox{myboxii}[1][]{
  breakable,
  freelance,
  title=#1,
  colback=white,
  colbacktitle=white,
  coltitle=black,
  fonttitle=\bfseries,
  bottomrule=0pt,
  boxrule=0pt,
  colframe=white,
  overlay unbroken and first={
  \draw[red!75!black,line width=3pt]
    ([xshift=5pt]frame.north west) -- 
    (frame.north west) -- 
    (frame.south west);
  \draw[red!75!black,line width=3pt]
    ([xshift=-5pt]frame.north east) -- 
    (frame.north east) -- 
    (frame.south east);
  },
  overlay unbroken app={
  \draw[red!75!black,line width=3pt,line cap=rect]
    (frame.south west) -- 
    ([xshift=5pt]frame.south west);
  \draw[red!75!black,line width=3pt,line cap=rect]
    (frame.south east) -- 
    ([xshift=-5pt]frame.south east);
  },
  overlay middle and last={
  \draw[red!75!black,line width=3pt]
    (frame.north west) -- 
    (frame.south west);
  \draw[red!75!black,line width=3pt]
    (frame.north east) -- 
    (frame.south east);
  },
  overlay last app={
  \draw[red!75!black,line width=3pt,line cap=rect]
    (frame.south west) --
    ([xshift=5pt]frame.south west);
  \draw[red!75!black,line width=3pt,line cap=rect]
    (frame.south east) --
    ([xshift=-5pt]frame.south east);
  },
}

\definecolor{myblue}{rgb}{0.9, 0.1, 0.94}
\definecolor{mygreen}{rgb}{0.64, 0.56, 0.88}
\definecolor{myyellow}{rgb}{0.68, 0.6, 0.1}
\definecolor{fancygreen}{rgb}{0.33, 0.68, 0.20}
\definecolor{salmon}{rgb}{0.94, 0.52, 0.49}
\definecolor{tablegreen}{rgb}{0.82, 0.94, 0.75}
\definecolor{tableblue}{rgb}{0.81, 0.90, 0.94}
\definecolor{tablered}{rgb}{0.97, 0.85, 0.85}
\definecolor{tableorange}{rgb}{0.96, 0.85, 0.81}
\definecolor{myorange}{rgb}{1.0, 0.49, 0.0}	
\definecolor{tlgreen}{rgb}{0.33, 0.68, 0.20}

\newenvironment{itemize*}%
 {\leftmargini=10pt\begin{itemize}%
  \setlength{\itemsep}{0pt}%
  \setlength{\parskip}{0pt}%
  }%
 {\end{itemize}}
\newenvironment{enumerate*}%
 {\begin{enumerate}%
  \setlength{\itemsep}{0pt}%
  \setlength{\parskip}{0pt}}%
 {\end{enumerate}}

\tikzset{%
    every node/.style={font=\tiny},
    parent/.style =          {align=center,text width=2cm,rounded corners=3pt, line width=0.3mm, fill=gray!10,draw=gray!80},
    child/.style =           {align=center,text width=2.0cm,rounded corners=3pt, fill=blue!10,draw=blue!80,line width=0.3mm},
    grandchild/.style =      {align=center,text width=2cm,rounded corners=3pt},
    greatgrandchild/.style = {align=center,text width=1.5cm,rounded corners=3pt},
    greatgrandchild2/.style = {align=center,text width=1.5cm,rounded corners=3pt},    
    referenceblock/.style =  {align=center,text width=1.5cm,rounded corners=2pt},
    pretrain/.style =           {align=center,text width=2.0cm,rounded corners=3pt, fill=blue!10,draw=blue!80,line width=0.3mm},   
    pretrain_work/.style =           {align=center, text width=8.5cm,rounded corners=3pt, fill=blue!10,draw=blue!0,line width=0.3mm},  
    template/.style =           {align=center,text width=2.0cm,rounded corners=3pt, fill=red!10,draw=red!80,line width=0.3mm},   
    template_work/.style =           {align=center,text width=8.5cm,rounded corners=3pt, fill=red!10,draw=red!0,line width=0.3mm},    
    answer/.style =           {align=center,text width=2.0cm,rounded corners=3pt, fill= cyan!10,draw= cyan!80,line width=0.3mm},   
    answer_work/.style =           {align=center,text width=8.5cm,rounded corners=3pt, fill= cyan!10,draw= cyan!0,line width=0.3mm},      
    multiple/.style =           {align=center,text width=2.0cm,rounded corners=3pt, fill= orange!10,draw= orange!80,line width=0.3mm},   
    multiple_work/.style =           {align=center,text width=8.5cm,rounded corners=3pt, fill= orange!10,draw= orange!0,line width=0.3mm},        
    tuning/.style =           {align=center,text width=2.0cm,rounded corners=3pt, fill= magenta!10,draw= magenta!80,line width=0.3mm},   
    tuning_work/.style =           {align=center,text width=8.5cm,rounded corners=3pt, fill= magenta!10,draw= magenta!0,line width=0.3mm},          
}

\usepackage{tikz}

\newcommand{\lstbg}[3][0pt]{{\fboxsep#1\colorbox{#2}{\strut #3}}}

\lstdefinelanguage{diff}{
  basicstyle=\ttfamily\small,
  morecomment=[f][\lstbg{red!20}]-,
  morecomment=[f][\lstbg{green!20}]+,
}
\lstdefinelanguage{diffpython}{
  language=diff,
  morekeywords={def, if, else, for, while, return, import, from, as, class, with, try, except, finally, raise, lambda, and, or, not, in, is, None, True, False},
  morecomment=[l]{\#},
  morestring=[b]",
  morestring=[b]',
}

\definecolor{darkgreen}{RGB}{50,100,0}
\definecolor{darkred}{RGB}{200, 0, 0}
\definecolor{lightblue}{RGB}{220,235,250}

\tcbset{
  takeawaysbox/.style={
    title={[Box Title]},
    colback=lightblue!80,
    colframe=black,
    fonttitle=\bfseries\small,
    coltitle=white,
    colbacktitle=black,
    enhanced,
    attach boxed title to top left={xshift=2.5mm,yshift=-2.5mm},
    boxed title style={rounded corners, size=small, colframe=black, colback=black},
    width=\linewidth,
    arc=3.5mm
  }
}

\definecolor{darkgreen}{RGB}{50,100,0}
\definecolor{darkred}{RGB}{200, 0, 0}

\definecolor{darkgreen}{RGB}{0,100,0} 

\setlist[itemize]{leftmargin=20pt}

\usepackage[edges]{forest}
\definecolor{hidden-blue}{RGB}{194,232,247}
\definecolor{hidden-black}{RGB}{20,68,106}

\usepackage{tabularx, booktabs, xcolor, colortbl}
\usepackage{pifont}   %
\usepackage{xstring}  %

\usepackage{multirow}
\usepackage{hyperref}
\usepackage{fontawesome5}

\usepackage[export]{adjustbox}

\definecolor{yes}{HTML}{C6EFCE}      %
\definecolor{no}{HTML}{FFC7CE}       %
\definecolor{partial}{HTML}{FFEB9C}  %
\definecolor{external}{HTML}{D9E1F2} %
\definecolor{hdr}{HTML}{F2F2F2}

\usepackage{amssymb}
\newcommand{\cmark}{\textcolor{darkgreen}{\boldmath$\checkmark$}}
\newcommand{\xmark}{\textcolor{darkred}{\boldmath$\times$}}

\newcommand{\cellstatus}[1]{%
  \begingroup
  \StrTrim{#1}[\statusval]%
  \IfStrEq{\statusval}{Yes}{\cellcolor{yes}\cmark}{}%
  \IfStrEq{\statusval}{No}{\cellcolor{no}\xmark}{}%
  \IfBeginWith{\statusval}{Yes (}{\cellcolor{yes}\cmark~\textit{\statusval\unskip}}{}%
  \IfStrEq{\statusval}{Partial}{\cellcolor{partial}\textbf{Partial}}{}%
  \IfStrEq{\statusval}{External}{\cellcolor{external}\textbf{External}}{}%
  \endgroup
}

\newenvironment{abstractenv}{
  \begin{tcolorbox}[
    colback=gray!5,    
    colframe=gray!30,   
    boxrule=0.5pt,       
    arc=2mm,             
    left=8pt, right=8pt,  
    top=8pt, bottom=8pt,
    coltitle=black,
    fonttitle={\bfseries} 
  ]
}{
  \end{tcolorbox}
}

%% file: content-config.tex
\usepackage{needspace}
\usepackage{flafter}
\usepackage{placeins}
\usepackage{pgfplots}
\pgfplotsset{compat=1.18}
\usepgfplotslibrary{groupplots}
\usepackage[capitalize,noabbrev]{cleveref}

\definecolor{atariup}{HTML}{2A78D6}
\definecolor{ataridown}{HTML}{E34948}
\definecolor{atarisame}{HTML}{8A8983}
\definecolor{atarigrid}{HTML}{E6E5E1}
\definecolor{atariaxis}{HTML}{52514E}

\let\REQUIRE\Require
\let\STATE\State
\let\FOR\For
\let\IF\If
\let\ENDIF\EndIf
\let\ENDFOR\EndFor
\newcommand{\RETURN}{\State\Return}

%% file: layout-config.tex
\titlespacing*{\section}{0pt}{2ex plus 2pt minus 1pt}{4pt}
\titlespacing*{\subsection}{0pt}{1.6ex plus 1pt minus 1pt}{3pt}
\titlespacing*{\subsubsection}{0pt}{1.3ex plus 1pt minus 1pt}{2pt}

\newcommand{\experimentfloatspacing}{%
  \captionsetup{skip=7pt}%
  \setlength{\textfloatsep}{18pt plus 2pt minus 2pt}%
  \setlength{\floatsep}{18pt plus 2pt minus 2pt}%
  \setlength{\intextsep}{16pt plus 2pt minus 2pt}%
}

\setlist{topsep=3pt,parsep=0pt,partopsep=0pt}

%% file: tex/000_abstract.tex

Large language models used as policies (LLM-as-policy) enable reasoning and planning, but invoking autoregressive inference for every local action incurs substantial overhead. The promise of \textbf{System 1+System 2} collaboration has attracted interest in fast System 1 models, yet existing approaches, such as JEV, rely primarily on LLMs. We introduce \textbf{TFM-as-Policy}, a fundamentally different paradigm in which frozen tabular foundation models (TFMs) acquire System 1 policies through in-context learning. Behavioral demonstrations form tabular context for action selection, with outcome conditioning where applicable. New interaction experience updates this context without gradient-based optimization. For complex tasks, an LLM serves as System~2, handling high-level decisions while the TFM executes local actions. We evaluate policy acquisition and context adaptation with TabPFN-3.5 and TabICLv2 on Atari and Meta-World. Context adaptation improves aggregate success for both models on their respective Meta-World tasks with imperfect demonstration-only performance. On Atari, both models improve in some games and regress in others. These results show task-dependent benefits from online adaptation. We evaluate dual-system collaboration on Pok\'emon, DoorKey, Catan, and Slay the Spire~2. Collaboration reduces LLM calls and input tokens on the first three tasks, preserving the observed LLM-only success rate on DoorKey and Catan while lowering the Pok\'emon win rate from 9/10 to 8/10. In Slay the Spire~2, collaboration raises the mean floor reached from 9.8 with PFN-only to 15.9 and reduces token use and active execution time by 74.8\% and 76.1\% relative to Codex-only, but its Act~1 clear rate remains 10\%, compared with 100\% for Codex-only. Together, the experiments demonstrate policy acquisition with frozen TFMs and identify the benefits and limitations of context adaptation and dual-system execution.

%% file: tex/title_demos.tex
\begingroup
\newsavebox{\demoframe}
\newcommand{\demo}[3]{%
  \sbox{\demoframe}{#2}%
  \href{\projectpageurl demos/#1.mp4}{%
    \vbox{\hbox{\usebox{\demoframe}}\kern 2.5pt
      \hbox to \wd\demoframe{\hss\strut #3\hss}}}%
}
\enlargethispage{36pt}
\vspace{6pt}
\noindent\begin{minipage}{\linewidth}
  \fontsize{9}{10}\selectfont
  \noindent{\small\bfseries Policy demonstrations}\hfill
  \textit{Click any image to watch the video.}\par
  \vspace{4pt}
  \hbox to \linewidth{%
    \demo{atari/Qbert}{%
      \includegraphics[trim={0 0 0 0},clip,height=.177\linewidth]{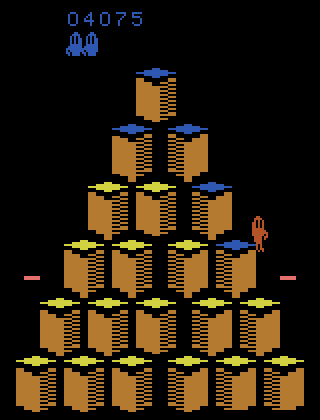}}{Qbert}\hfil
    \demo{atari/Boxing}{%
      \includegraphics[trim={16 16 0 0},clip,height=.177\linewidth]{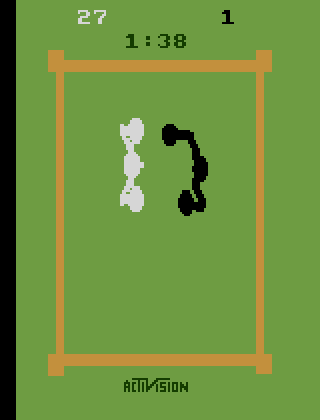}}{Boxing}\hfil
    \demo{atari/Breakout}{%
      \includegraphics[trim={0 8 0 0},clip,height=.177\linewidth]{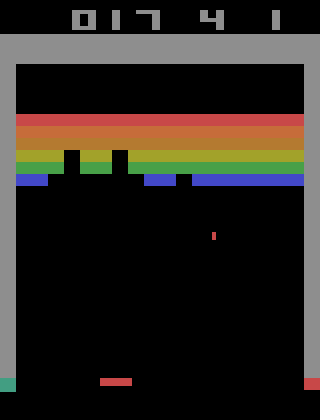}}{Breakout}\hfil
    \demo{atari/Seaquest}{%
      \includegraphics[trim={16 14 0 14},clip,height=.177\linewidth]{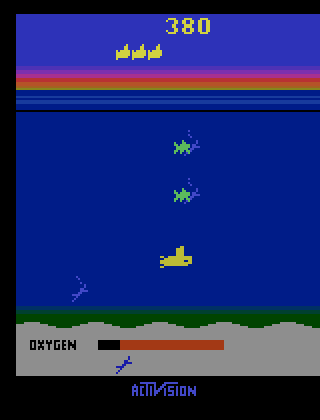}}{Seaquest}\hfil
    \demo{metaworld/bin-picking}{%
      \includegraphics[trim={240 98 240 214},clip,height=.177\linewidth]{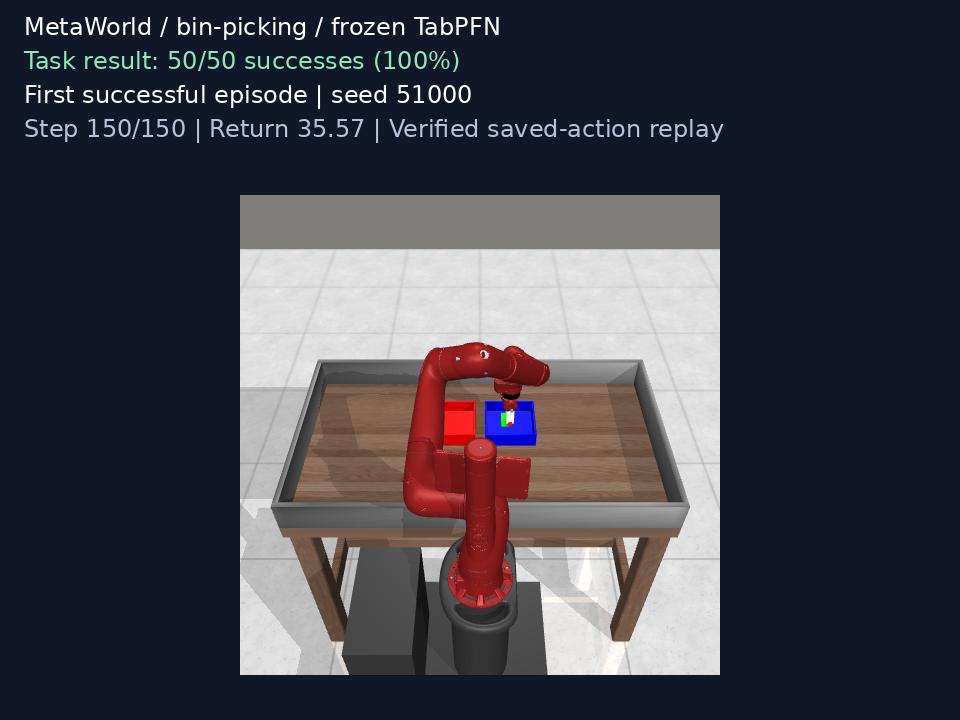}}{Bin picking}\hfil
    \demo{metaworld/hammer}{%
      \includegraphics[trim={240 98 240 214},clip,height=.177\linewidth]{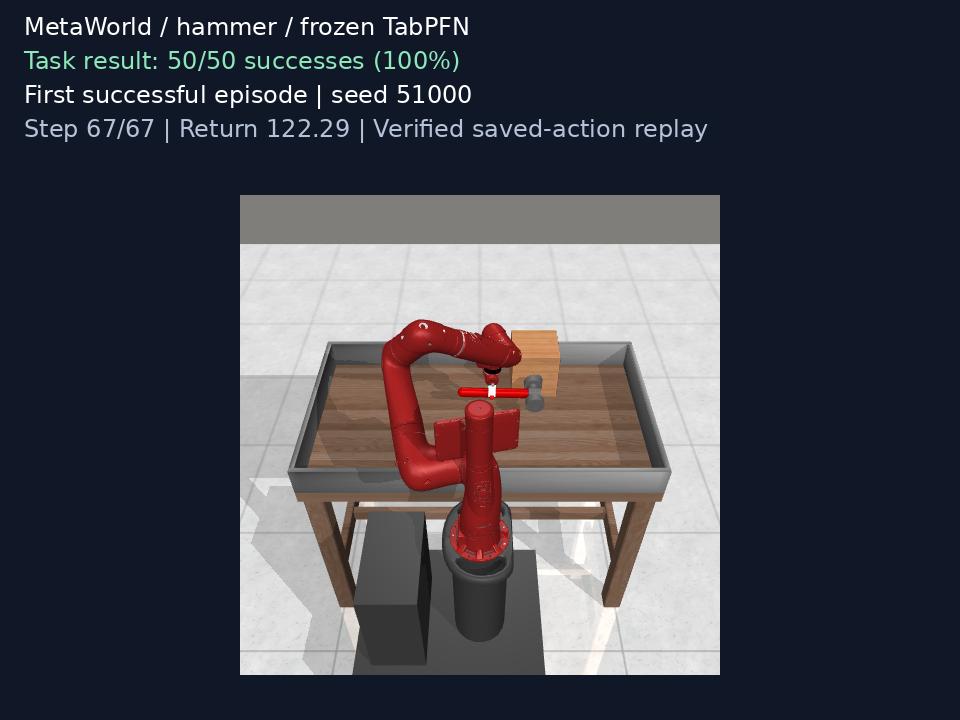}}{Hammer}%
  }
  \vspace{5pt}
  \hbox to \linewidth{%
    \demo{dual-system/pokemon}{%
      \includegraphics[trim={206 251 927 165},clip,height=.200\linewidth]{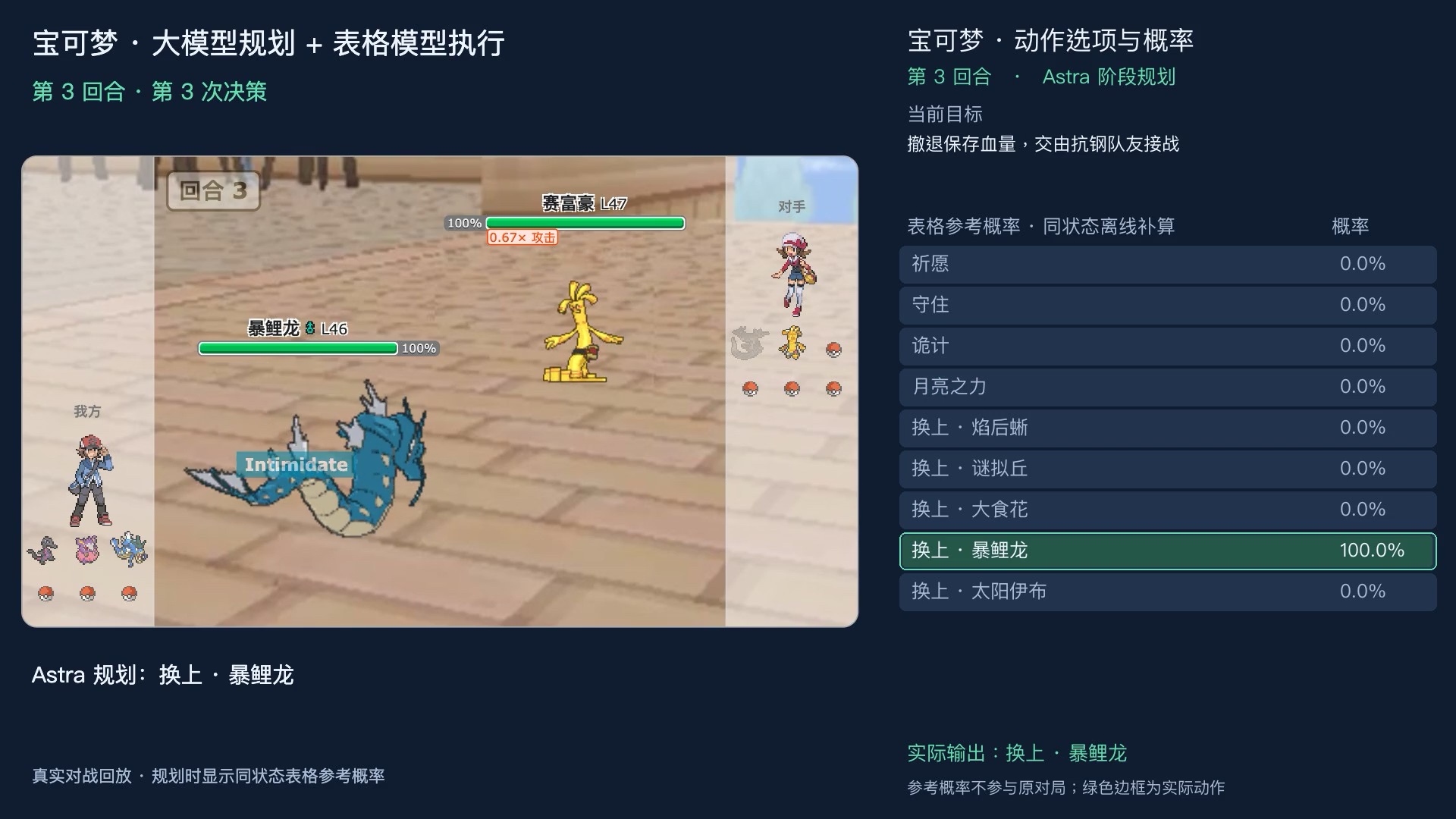}}{Pok\'emon}\hfil
    \demo{dual-system/doorkey}{%
      \includegraphics[trim={71 20 665 100},clip,height=.200\linewidth]{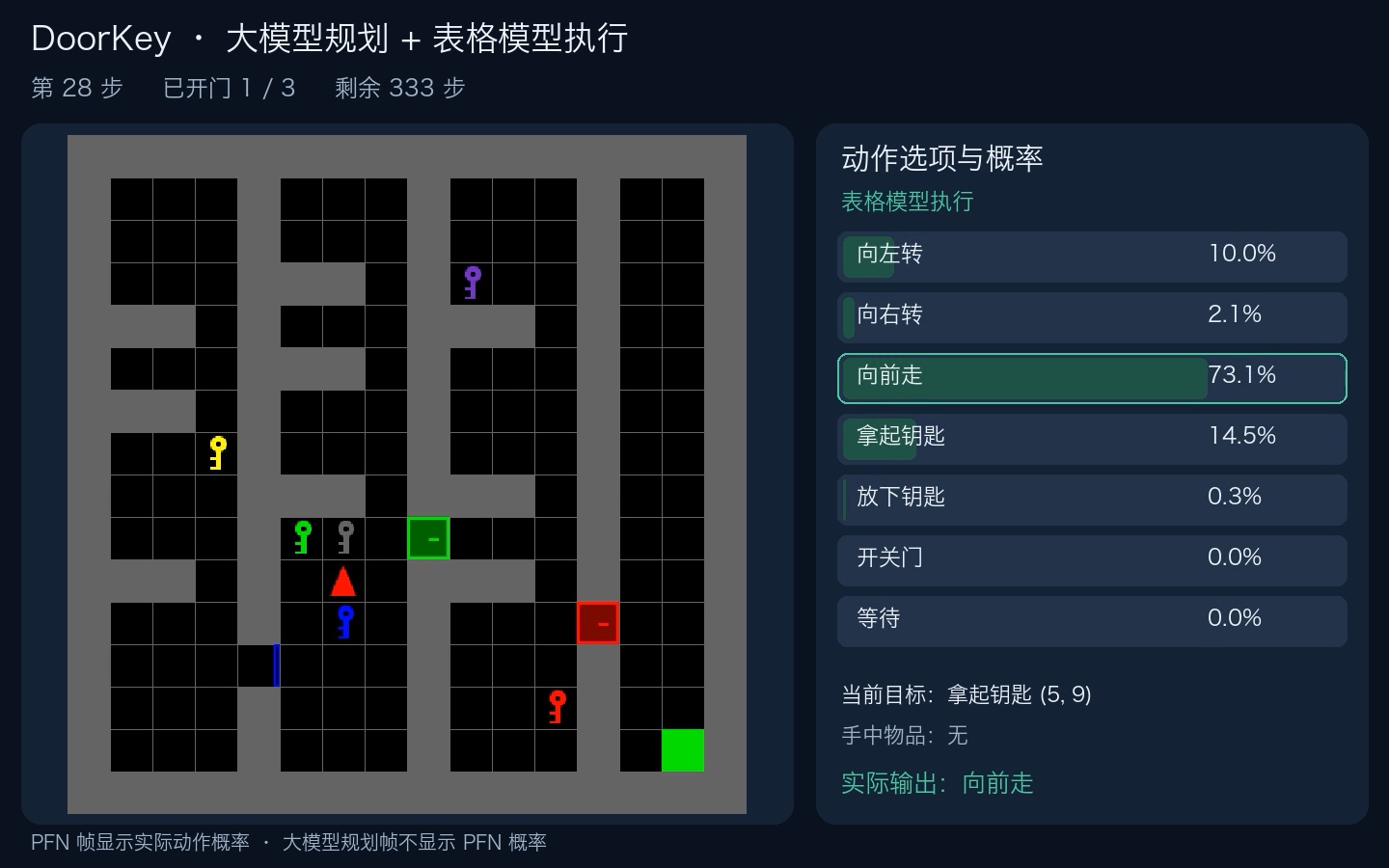}}{DoorKey}\hfil
    \demo{dual-system/catan}{%
      \includegraphics[trim={166 119 870 171},clip,height=.200\linewidth]{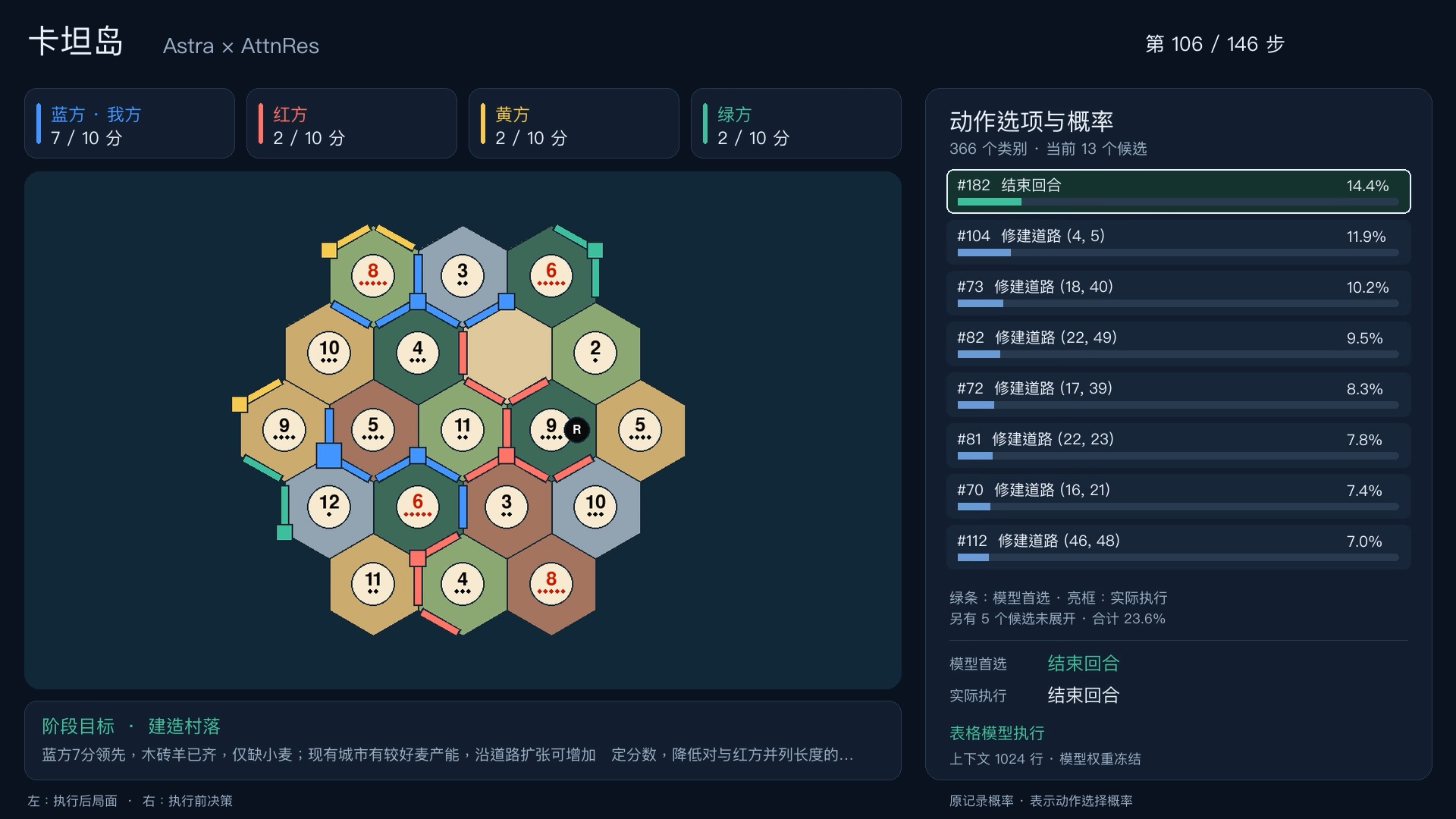}}{Catan}\hfil
    \demo{dual-system/slay-the-spire-2}{%
      \includegraphics[trim={95 0 95 0},clip,height=.200\linewidth]{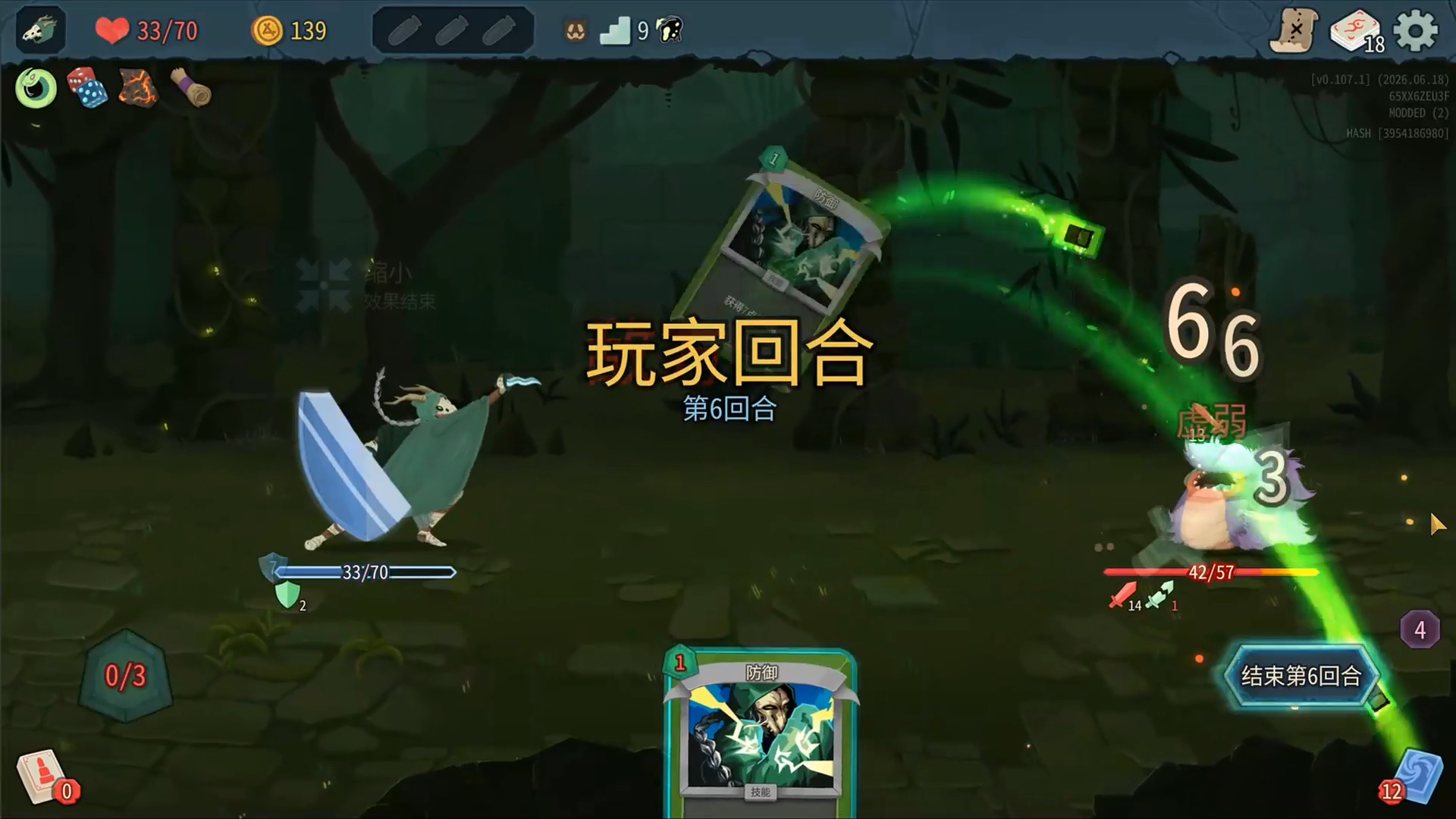}}{Slay the Spire 2}%
  }
\end{minipage}\par
\endgroup

%% file: tex/001_introduction.tex
\section{Introduction}
\label{sec:introduction}

Recent advances in large language models (LLMs) have substantially strengthened the reasoning and planning capabilities of intelligent agents~\citep{wang2024agents,zhang2026system}, yet enabling efficient sequential action remains a major challenge. In step-by-step LLM-as-policy agents such as ReAct, the same model generates reasoning traces and task-specific actions~\citep{yao2023react}. Consequently, many local decisions that require only a rapid response still depend on autoregressive generation, sometimes with additional reasoning. In tasks that demand frequent interaction, such as games and embodied control, repeated autoregressive inference can introduce substantial latency and computational overhead. Viewed through the lens of dual-process theories in cognitive science~\citep{evans2013dual}, this reflects an insufficient functional separation between System~2, responsible for deliberative reasoning and planning, and System~1, responsible for fast, intuitive decisions.  A central challenge for efficient action is therefore to build a System~1 policy model that can independently handle frequent local decisions, without paying the full cost of language-based reasoning for every action.

\input{tex/fig_overview}

Recent decision-oriented foundation models offer new possibilities for building System~1. For example, models such as Jev depart from conventional autoregressive generation and directly produce structured decisions, highlighting the potential of foundation models for efficient action~\citep{typesafe2026jev}. Efficient execution is one aspect of System~1; acquiring task-specific behavior and adapting it through interaction are also important. An execution policy should be able to use behavioral demonstrations and incorporate experience collected during subsequent interaction. Efficient structured decision outputs alone do not establish these capabilities. This motivates our central question: What kind of System~1 model can acquire a policy from behavioral examples, adapt through newly collected experience, and serve as the local executor in an LLM-guided agent without task-specific weight updates?


We introduce tabular foundation models (TFMs) into policy learning to build a System~1 that learns in context without parameter updates to answer this question. Recent surveys situate TFMs within the broader development of transferable and general-purpose tabular learning~\citep{jiang2026tabular}. TFMs such as TabPFN~\citep{hollmann2023tabpfn,hollmann2025accurate} and TabICL~\citep{qu2025tabicl} use in-context learning (ICL) to predict new samples from labeled examples provided in the input context, without updating their pretrained parameters for the current dataset. TFMs have also been applied to robot policy learning: TFM-S3 uses a pretrained TFM to predict candidate-policy returns and guide exploration~\citep{ou2026robot}. Our focus is instead to use the frozen TFM itself as an action predictor. We exploit this property by establishing a correspondence between tabular prediction and policy learning: environment states become input features, agent actions become prediction targets, and existing behavioral trajectories become state--action demonstrations in the context. This recasts action selection in a new state as conditional prediction from in-context demonstrations. By additionally incorporating goal or outcome conditions, the same framework supports goal-conditioned policies that select actions according to the current state and desired outcome. This design extends TFMs from static tabular prediction to sequential decision-making, enabling them to acquire policies directly from contextual demonstrations and act in closed-loop environments with frozen model parameters. It thus provides a route to task adaptation through behavioral context.

Moreover, we study policy adaptation through autonomous interaction and updates to contextual experience. Policy adaptation without test-time weight updates has precedents in Algorithm Distillation, which learns from RL training histories, and Reflexion, which uses linguistic feedback~\citep{laskin2023algorithm,shinn2023reflexion}. We investigate adaptation by updating the behavioral examples supplied to a frozen tabular predictor. Context serves as an updatable representation of the policy, so behavior depends on both the pretrained model and the experience currently available in context. The agent collects states, actions, and feedback during interaction, then labels and selects experiences for subsequent action predictions. This allows the policy to change without parameter updates. With both models, context updates yield aggregate gains on the selected Meta-World tasks and mixed effects across Atari games.

Finally, we build a collaborative decision-making architecture comprising a TFM-driven System~1 and an LLM-driven System~2. Prior work such as Code as Policies separates language-model program generation from execution through control APIs~\citep{liang2023code}. We study a design in which behavioral context supplies the execution policy. The LLM handles goal interpretation, strategic planning, and deliberative decisions when needed, while the TFM selects local actions. In goal-conditioned tasks, the LLM supplies intermediate goals to the executor. In Slay the Spire~2, the division assigns strategic choices to the LLM and routine combat actions to the TFM, with task-specific rules handling additional decisions. We evaluate collaboration on Pok\'emon, DoorKey, Catan, and Slay the Spire~2, measuring task outcomes alongside inference cost. The results show reductions in LLM usage or execution time, with performance trade-offs that depend on the task and the allocation of decisions between the two systems.

Our main contributions are as follows:
\begin{enumerate}[leftmargin=*,itemsep=0pt,topsep=0pt]
  \item Policy acquisition through in-context learning without parameter updates. We supply behavioral demonstrations as tabular context to TabPFN-3.5 and TabICLv2 and evaluate closed-loop execution on 56 games from Atari-57 and all 50 Meta-World tasks.
  \item Context-based policy adaptation through interaction experience. Updating the context improves aggregate Meta-World success for both models on their respective imperfect-task subsets, with gains and regressions across Atari games.
  \item We combine an LLM planner with a TFM executor on Pokémon, DoorKey, Catan, and Slay the Spire 2, demonstrating the potential of dual-system collaboration with the TFM.
\end{enumerate}

%% file: tex/fig_overview.tex
\begin{figure}[t]
  \centering
  \includegraphics[width=0.9\linewidth]{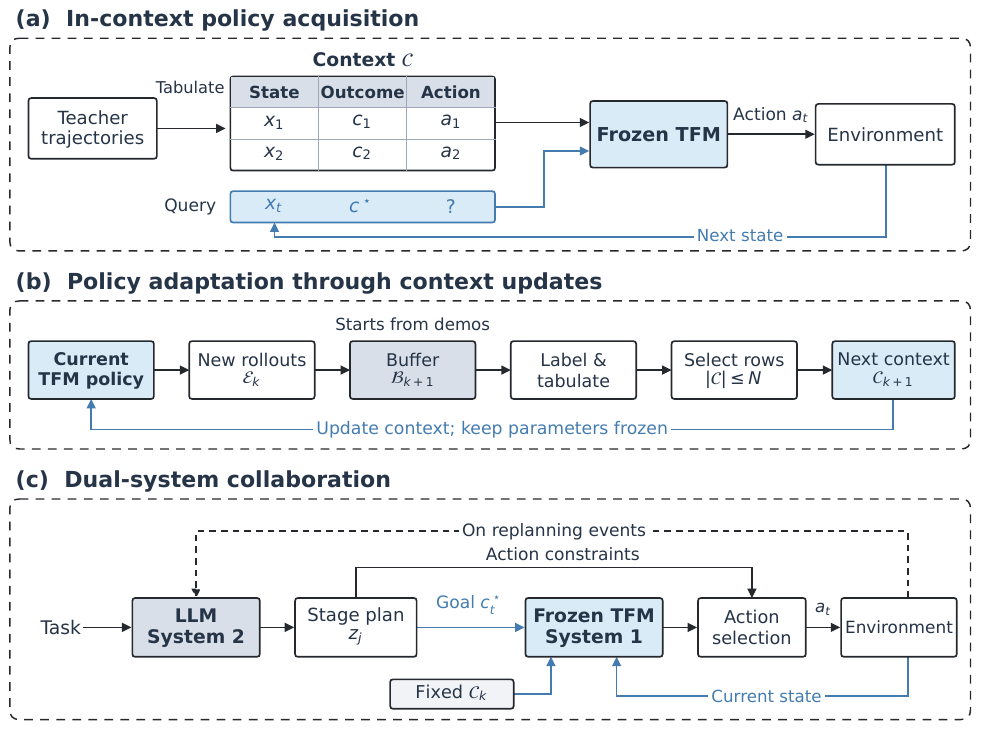}
  \caption{TFM as Policy: three mechanisms sharing one frozen table foundation model.}
  \label{fig:method-overview}
\end{figure}

%% file: tex/002_preliminaries.tex
\section{Preliminaries}
\label{sec:preliminaries}

\paragraph{Markov Decision Process (MDP).}
We model sequential decision-making tasks as a Markov decision process $\mathcal M=(\mathcal S,\mathcal A,P,r,\rho_0)$, where $\mathcal S$ and $\mathcal A$ are the state and action spaces, $P(s'\mid s,a)$ is the transition distribution, $r(s,a)$ is the reward function, and $\rho_0$ is the initial state distribution. At timestep $t$, the agent selects an action according to its policy $\pi(a_t\mid s_t)$ given the current state $s_t$, receives reward $r_t=r(s_t,a_t)$, and transitions to $s_{t+1}\sim P(\cdot\mid s_t,a_t)$. An episode produces a trajectory $\tau=(s_0,a_0,r_0,\ldots,s_T)$ of length $T$, and the policy aims to maximize the expected cumulative return:
\begin{equation}
  J(\pi)=\mathbb E_{\tau\sim p_\pi}
  \left[\sum_{t=0}^{T-1}r_t\right],
  \label{eq:policy-objective}
\end{equation}
where $p_\pi$ is the trajectory distribution induced by the initial state distribution, environment transitions, and policy.

\Needspace{4\baselineskip}
\paragraph{Tabular Foundation Models (TFMs).}
The TFMs considered in this work are pretrained entirely on synthetic tabular data, using data-generating priors that include structural causal models to construct diverse prediction tasks by sampling causal graphs and generative mechanisms among variables; this pretraining involves neither policy-learning tasks nor agent interaction trajectories~\citep{hollmann2025accurate,qu2025tabicl}. Given a labeled context dataset $\mathcal C=\{(x_i,y_i)\}_{i=1}^{N}$, where $x_i\in\mathbb R^d$ denotes the features and $y_i\in\mathcal Y$ the target, the model uses attention to incorporate contextual examples and produces a conditional prediction for a query $x_\ast$:
\begin{equation}
  p_\theta(y_\ast\mid x_\ast,\mathcal C),
  \label{eq:tfm-prediction}
\end{equation}
where $\theta$ denotes the pretrained parameters and $\mathcal Y$ contains discrete classification labels or continuous regression targets. The model adapts to different prediction tasks through its input context $\mathcal C$, while keeping $\theta$ fixed during inference without task-specific parameter updates.

%% file: tex/003_method.tex
\section{Method}
\label{sec:method}

\Cref{fig:method-overview} summarizes our framework. TFM as Policy turns a pretrained tabular foundation model into a policy that adapts through behavioral context. We first organize demonstrations into a table from which System~1 predicts actions (\cref{sec:policy-acquisition}). We then use interaction feedback to update this table and refine the policy without changing its parameters (\cref{sec:context-improvement}). Finally, we combine this executor with an LLM that provides high-level guidance for complex tasks (\cref{sec:dual-system}). All three components share the same action-prediction interface, with the TFM parameters frozen throughout.

\subsection{In-Context Policy Acquisition}
\label{sec:policy-acquisition}

Our starting point is to express action selection as tabular prediction: states provide input features, executed actions provide targets, and demonstrations provide context. Given demonstration trajectories $\mathcal D_{\mathrm{demo}}$, let $x_t=\phi(s_t)\in\mathbb R^d$ be a numerical representation of the current state. The task-specific encoder $\phi$ is fixed and shared between demonstration construction and execution, using only information available when the action is selected. The simplest behavioral context and its induced action distribution are
\begin{align}
  &\mathcal C_{\mathrm{demo}}^{\mathrm{BC}}
  =\{(\phi(s_t),a_t):\tau\in\mathcal D_{\mathrm{demo}},\,0\leq t<T_\tau\},\nonumber\\
  &\pi_{\theta,\mathcal C}^{\mathrm{BC}}(a\mid s)
  =p_\theta(a\mid\phi(s),\mathcal C).
  \label{eq:context-bc}
\end{align}
Thus, constructing a context yields an imitation policy that can be queried immediately, without optimizing model weights on the demonstrations.

State--action pairs alone do not explicitly distinguish behaviors with different outcomes. We therefore augment each example with an outcome $c_t=\ell(\tau,t)$ computed from the observed trajectory. This can encode task success, a local event, or a finite-window return, for example,
\begin{equation}
  c_t=\sum_{j=0}^{\min(L,T_\tau-t)-1}r_{t+j},
  \label{eq:outcome-label}
\end{equation}
where $L$ is the labeling horizon and $T_\tau$ is the trajectory length. The label describes an observed outcome following the action, rather than an isolated causal effect of that action.

Writing $\operatorname{Tab}_{\ell}$ for this trajectory-to-table transformation, the context and the induced System~1 action distribution become
\begin{align}
  &\mathcal C
  \subseteq\operatorname{Tab}_{\ell}(\mathcal D)
  =\{([\phi(s_t),c_t],a_t):\tau\in\mathcal D,\,0\leq t<T_\tau,\,c_t=\ell(\tau,t)\},
  \label{eq:behavioral-context}\\
  &\pi_{\theta,\mathcal C}^{(1)}(a\mid s,c^\star)
  =p_\theta(a\mid[\phi(s),c^\star],\mathcal C).
  \label{eq:system1-policy}
\end{align}
Historical outcomes $c_t$ are labeled after their feedback becomes available, whereas the query condition $c^\star$ specifies a desired outcome without accessing future feedback. Outcome labels need not be ordered scores: categorical labels can also identify local goals. Their encoding and meaning are kept consistent between the context and the query. Omitting the outcome condition recovers \cref{eq:context-bc}.

For discrete actions, we mask invalid actions and select the highest-probability admissible action. For continuous control, we use a regression backend, predict each action coordinate, and apply the prescribed action-space bounds. After each action, the agent receives the next state and queries the model again, yielding closed-loop control. A fixed context can reuse context encodings where supported by the backend; preparing these encodings does not update pretrained parameters. The resulting policy acquires its task-specific behavior entirely from the supplied examples.

\paragraph{Continuous-control instantiation.}
For robotic manipulation, we instantiate the same outcome-conditioned table with continuous action targets. Each action coordinate is predicted from the shared state--outcome input by a frozen regression model, and the resulting vector is clipped to the environment's action bounds. A coordinate that is constant throughout the context retains that value. The outcome label records local progress under a task-specific state potential, while the query specifies positive progress. Demonstrations and autonomous experience use the same encoder and labeling rule. Adaptation follows the existing context-update procedure, with updates between episodes and a fixed context during evaluation.

\Needspace{8\baselineskip}
\subsection{Policy Improvement through Context Updates}
\label{sec:context-improvement}

A fixed demonstration context limits the experience available to the policy. Since action predictions depend on that context, new interaction experience can refine the policy by changing its examples. We distinguish the trajectory buffer $\mathcal B_k$ from the capacity-limited context $\mathcal C_k$ at context-update interval $k$, initializing $\mathcal B_0=\mathcal D_{\mathrm{demo}}$. The current policy collects experience $\mathcal E_k$, consisting of complete trajectories or trajectory segments, after which we construct the next context:
\begin{equation}
  \mathcal B_{k+1}=\mathcal B_k\cup\mathcal E_k,
  \qquad
  \mathcal C_{k+1}
  =\operatorname{Select}_{N}\!\left(\operatorname{Tab}_{\ell}(\mathcal B_{k+1})\right),
  \qquad |\mathcal C_{k+1}|\leq N.
  \label{eq:context-update}
\end{equation}

\begin{algorithm}[t]
  \caption{Policy adaptation through behavioral context}
  \label{alg:context-adaptation}
  \begin{algorithmic}[1]
    \REQUIRE Frozen TFM $p_\theta$, demonstrations $\mathcal D_{\mathrm{demo}}$, labeler $\ell$, selector $\operatorname{Select}_N$, adaptation rounds $K$
    \STATE $\mathcal B_0\gets\mathcal D_{\mathrm{demo}}$
    \STATE $\mathcal C_0\gets\operatorname{Select}_N(\operatorname{Tab}_{\ell}(\mathcal B_0))$
    \FOR{$k=0,\ldots,K-1$}
      \STATE Bind $p_\theta$ to $\mathcal C_k$ without updating $\theta$
      \STATE Collect $\mathcal E_k$ with the current policy and the specified collection rule
      \STATE $\mathcal B_{k+1}\gets\mathcal B_k\cup\mathcal E_k$
      \STATE Label eligible experience using $\ell$
      \STATE $\mathcal C'\gets\operatorname{Select}_N(\operatorname{Tab}_{\ell}(\mathcal B_{k+1}))$
      \STATE $\mathcal C_{k+1}\gets\mathcal C'$
      \IF{a development acceptance rule is used and rejects $\mathcal C'$}
        \STATE $\mathcal C_{k+1}\gets\mathcal C_k$
      \ENDIF
    \ENDFOR
    \RETURN $\pi_{\theta,\mathcal C_K}^{(1)}$
  \end{algorithmic}
\end{algorithm}

Collection executes the current policy, optionally with a task-specific
exploration rule. In the Atari and continuous-control instantiations,
the context remains fixed throughout each episode; outcome labeling and
context reconstruction occur between completed episodes. Here, $k$
indexes context-update intervals. Atari collects autonomous experience
directly with System~1 and accepts each scheduled context update without
a development acceptance test. During final evaluation, the context
remains fixed. Only samples with sufficient outcome evidence enter the
table: an unavailable or censored outcome is not automatically treated
as a failure. The labeling function remains unchanged across update
intervals so that new and existing examples share the same prediction
semantics.

We implement context selection by first removing duplicate feature--outcome--action rows and then enforcing source quotas within the total capacity $N$. A concrete uniform-selection instance reserves $m$ randomly sampled demonstration rows, randomly orders the remaining candidates, and adds rows until the context is full or the candidates are exhausted, admitting at most $b$ autonomous-interaction rows. The quotas satisfy $0\leq m\leq N$ and $0\leq b\leq N-m$, with at least $m$ distinct eligible demonstrations available. This retains an anchor to the initial behavior while allowing new experience to occupy the remaining capacity.

An outcome-balanced variant groups candidates by source and outcome label, shuffles each group, and visits the groups in round-robin order under the same quotas. This is useful when frequent outcomes would otherwise dominate a categorical context. Lower-return or unsuccessful experience can remain informative because its observed outcome is included explicitly; it is not presented as an unconditional example of desired behavior. Selection is global for each context snapshot rather than recomputed for every query state.

Across rounds, the policy changes from $\pi_{\theta,\mathcal C_k}^{(1)}$ to $\pi_{\theta,\mathcal C_{k+1}}^{(1)}$, while $\theta$ remains fixed. Improvement is therefore pursued through the composition of behavioral context. It is not assumed to be monotonic: its effectiveness depends on the collected experience and selection rule. If candidate updates are evaluated before acceptance, that decision uses a separate development protocol. Final evaluation trajectories and feedback never enter context construction or update selection. \Cref{alg:context-adaptation} summarizes the adaptation loop.



\Needspace{8\baselineskip}
\subsection{Dual-System Collaboration}
\label{sec:dual-system}

For multi-stage tasks, an LLM translates the task instruction into a stage-level plan, while the TFM executes local actions under structured goals and constraints. A plan can remain active across multiple decisions. The two systems communicate through an explicit interface, so the TFM need not interpret a free-form language plan.

Let $q$ be the task instruction and $t_j$ the $j$th planning time. System~2 produces a plan $z_j$ using the current state and the preceding plan, with $z_{-1}=\varnothing$:
\begin{equation}
  z_j\sim\pi_\psi^{(2)}(\cdot\mid s_{t_j},q,z_{j-1}),
  \qquad
  c_t^\star=\eta(s_t,z_j),
  \qquad
  \mathcal A_t^{z}=\mathcal A(s_t)\cap\Gamma(s_t,z_j).
  \label{eq:system2-plan}
\end{equation}
Here $\mathcal A(s_t)$ is the environment's legal action set, $\eta$ maps the active plan to an outcome condition, and $\Gamma$ specifies stage-compatible actions. Plans without additional action constraints use $\Gamma(s_t,z_j)=\mathcal A(s_t)$. The condition returned by $\eta$ uses the same vocabulary as the outcome labels in \cref{eq:behavioral-context}.

On execution steps between planning calls, the discrete-action executor selects
\begin{equation}
  a_t=\arg\max_{a\in\mathcal A_t^{z}}
  p_\theta(a\mid[\phi(s_t),c_t^\star],\mathcal C_k).
  \label{eq:guided-execution}
\end{equation}
Continuous tasks use the corresponding constrained regression executor. The context $\mathcal C_k$ remains fixed within the episode; changing the active goal or stage changes the query and its constraints, not the demonstration table.

In the Pok\'emon instantiation, a plan assigns team roles and conditional branches, with local goals such as applying pressure, recovering health, boosting statistics, inflicting status, or switching. Historical examples are labeled by observed local outcomes using the same goal vocabulary. This makes the planner's instruction a query to an outcome-conditioned policy rather than an unconstrained textual prompt to the executor.

System~2 is invoked at episode initialization and subsequently at task-defined replanning events. In the Pok\'emon instantiation, these include a change in the active opponent, a change in battlefield conditions, or the absence of a plan-compatible action supported by the table. System~2 can also select the action on the planning step, after which System~1 resumes local execution. Conditional branches already specified in the plan are evaluated locally without another LLM call.

Collaboration does not require context adaptation during evaluation. When collaborative trajectories are collected in the adaptation phase, their executed actions and observed outcomes can enter the same labeling and selection pipeline as other experience, with their action sources retained. Final evaluation uses a fixed context.

A planning call can guide multiple local actions. With $\mathcal I_1$ and $\mathcal I_2$ indexing actual TFM and LLM calls and $C_{\mathrm{context}}$ covering context preparation and updates, total inference cost is
\begin{equation}
  C_{\mathrm{total}}
  =C_{\mathrm{context}}
  +\sum_{i\in\mathcal I_1}C_i^{(1)}
  +\sum_{j\in\mathcal I_2}C_j^{(2)},
  \label{eq:dual-system-cost}
\end{equation}
We report task performance, model-call counts, and end-to-end latency.

%% file: tex/004_experiments.tex
\section{Experiments}
\label{sec:experiments}

We study two questions: whether a frozen TFM can acquire a policy from
behavioral context and adapt it through interaction, and whether combining
TFM execution with LLM reasoning improves task performance and inference
cost. Section~\ref{sec:exp-policy} evaluates acquisition and context
adaptation on Atari and Meta-World. Section~\ref{sec:exp-collaboration}
evaluates dual-system collaboration on three tasks and examines its
limitations in a Slay the Spire~2 case study.

\subsection{Policy Acquisition and Context Adaptation}
\label{sec:exp-policy}

\begin{table}[t]
\centering
\caption{Meta-World success before and after adaptation. The
acquisition column covers all 50 tasks. The adaptation columns cover
each model's own tasks below 50/50 at acquisition, using the same
50 goal variants and matched reset seeds before and after adaptation.}
\label{tab:metaworld-context-adaptation}
\small
\setlength{\tabcolsep}{4pt}
\begin{tabular}{@{}lrrrr@{}}
\toprule
& Acquisition & \multicolumn{3}{c}{Adaptation subset} \\
\cmidrule(l){3-5}
Model & All tasks (demo) & Tasks & Demo & After 5 ep. \\
\midrule
TabPFN-3.5 & 2,037/2,500 (81.48\%) & 23 & 687/1,150 (59.74\%) & 755/1,150 (65.65\%) \\
TabICLv2   & 1,967/2,500 (78.68\%) & 25 & 717/1,250 (57.36\%) & 770/1,250 (61.60\%) \\
\bottomrule
\end{tabular}
\end{table}

\subsubsection{Evaluation Setup}
We evaluate frozen TabPFN-3.5~\citep{priorlabs2026tabpfn35} and
TabICLv2~\citep{qu2026tabiclv2} predictors under the same acquisition
and adaptation protocols in each benchmark.

\paragraph{Atari.}
Both models classify actions from current and previous RAM observations
and a desired outcome of $+1$. They start from the same two PPO teacher
episodes per game. The adapted context adds up to 2,000 autonomous
examples collected over ten episodes, with updates at episode boundaries.
Each setting is evaluated on ten matched seeds with a fixed context
and a 20,000-decision cap. Results cover the 56 games with completed
evaluations in both settings for both models.

\paragraph{Meta-World.}
Both models regress continuous actions from current and previous
goal-observable states, conditioned on a positive short-horizon change
in state potential. On each of the 50 tasks, they share a 128-row
demonstration context and evaluate on 50 goal variants with separate
reset seeds. For each model, we report adaptation on tasks where that
model scores below 50/50 with demonstrations alone. Five autonomous
episodes add up to 64 examples to the original teacher rows. The
final context is evaluated on the same goals and matched reset seeds.

In both benchmarks, model weights stay fixed and evaluation trajectories
and feedback are excluded from context construction. Appendix~\ref{app:policy-details}
details action representations, labels, context selection, and seeds.

\subsubsection{Results}
\paragraph{Meta-World adaptation.}
After five episodes, aggregate success improves by 5.91 percentage
points for TabPFN-3.5 and 4.24 for TabICLv2 on their respective subsets
(Table~\ref{tab:metaworld-context-adaptation}). Some tasks regress for
each model. Appendix Table~\ref{tab:metaworld-adaptation-per-task} shows
the per-task changes.

\begin{figure}[p]
\centering
\includegraphics[width=\linewidth]{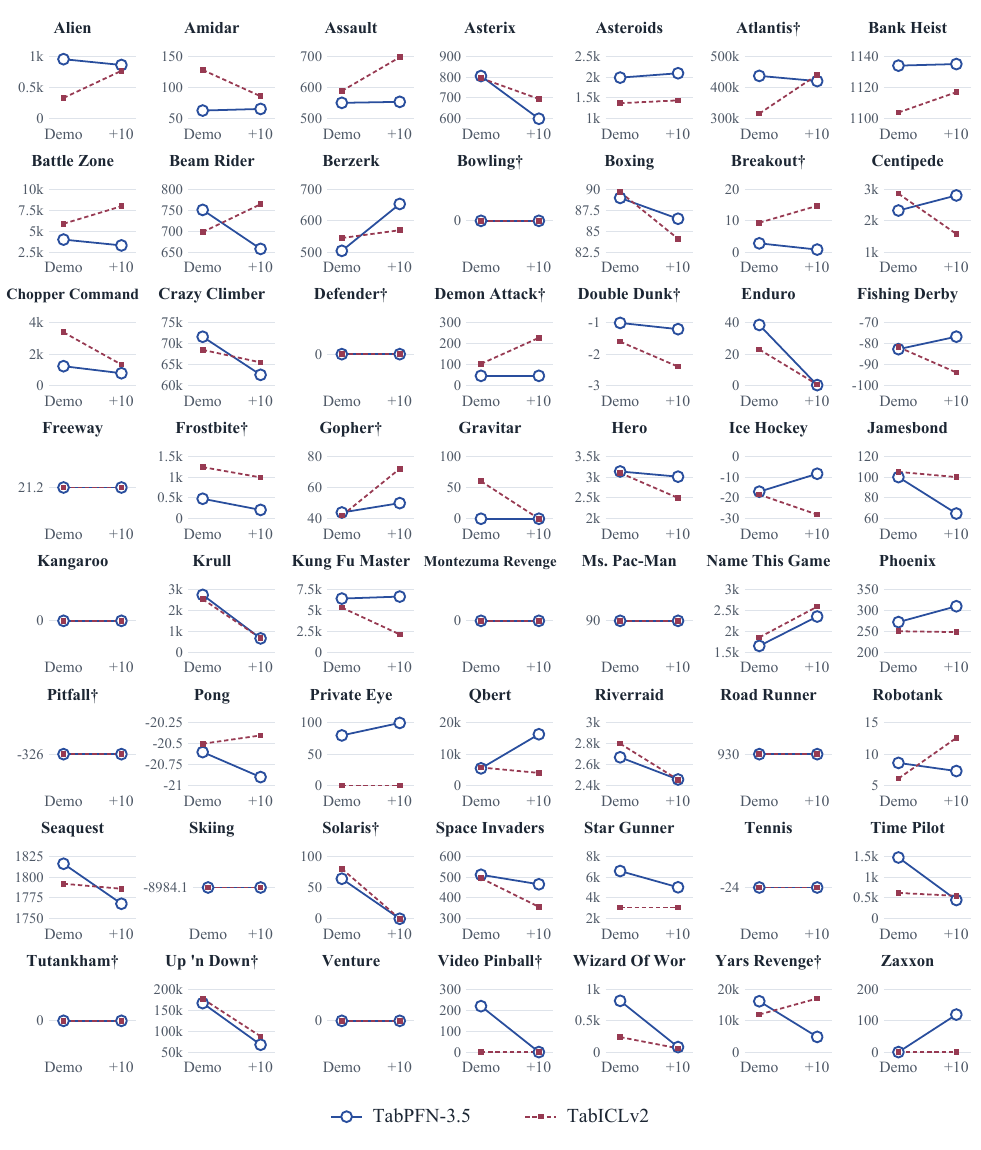}
\caption{Mean raw Atari returns for TabPFN-3.5 and TabICLv2 with
demonstrations alone (Demo) and after ten adaptation episodes (+10).
Each point averages ten matched evaluation seeds. The models share a
vertical scale within each game, and scales vary across games.
$^\dagger$At least one evaluation episode reached the decision cap.}
\label{fig:atari-model-comparison}
\end{figure}

\paragraph{Atari acquisition and adaptation.}
After ten episodes, mean return improves in 15 games for each model.
The models both improve in six games and both decline in 17.
With demonstrations alone, TabPFN-3.5 leads in 24 games and TabICLv2 in
19, with 13 ties. After adaptation, the corresponding counts are 19,
22, and 15. Figure~\ref{fig:atari-model-comparison} shows how each model's
mean return changes across all 56 games. Appendix
Table~\ref{tab:atari-per-game} reports exact means and standard deviations.

\Needspace{6\baselineskip}
\subsubsection{Limitations of Context Adaptation}
\label{sec:atari-failure}
Both models show that adding interaction experience can raise or lower
return. Greedy action selection determines what each policy collects,
and the update rule accepts all scheduled additions. Atari event labels
and Meta-World potential changes provide local feedback, while evaluation
measures episode return or task success.

Each model uses one adaptation sequence per task. The Atari seeds
measure variation across evaluation episodes from a fixed context,
and capped episodes contribute truncated returns. Meta-World evaluates
the demonstration goal distribution under separate reset seeds.
Context capacity also increases during adaptation. Repeated adaptation
sequences and capacity-matched comparisons would help separate the
effect of the collected examples from variation across sequences and
context sizes. Appendix~\ref{app:adaptation-observations} provides
additional observations.

\subsection{Dual-System Collaboration}
\label{sec:exp-collaboration}

\subsubsection{Evaluation Setup}
We evaluate five configurations on Pokémon battles, DoorKey navigation,
and Catan. The LLM-only baseline selects actions directly. We test two
System~1 executors, AttnRes and TabPFN-3.5, each with and without an
LLM planner. Without a planner, each executor acts toward an episode-level
goal. In collaboration, the LLM sets intermediate goals and replans
when a goal is reached or execution stalls. Executor weights and
demonstrations remain fixed.

\Needspace{3\baselineskip}
We measure success, time, LLM calls, and
input and output tokens over ten matched-seed episodes per configuration
and task. Slay the Spire~2 uses a separate division of decisions with
auxiliary rules (Appendix~\ref{app:collaboration-details}).

\subsubsection{Results on Pokémon, DoorKey, and Catan}
On all three tasks, both executors succeed more often with an LLM
planner than alone, while using fewer LLM calls and input tokens than
LLM-only (Table~\ref{tab:dual-system-results}). On DoorKey and Catan,
both collaborative agents match LLM-only's 10/10 success rate.
On DoorKey, mean episode time falls by 63.6\% with AttnRes and 84.2\%
with TabPFN-3.5 relative to LLM-only, as calls per episode fall from
68.7 to 12.3 and 5.5, respectively. On Catan, the corresponding time
reductions are 60.0\% and 62.0\%, with calls falling from 56.6 to
26.9 and 32.7.

\begin{table}[!b]
\centering
\caption{Results on three tasks. Time, LLM calls, and token usage are averaged over all ten episodes per method. Input tokens include cached tokens.}
\label{tab:dual-system-results}
\fontsize{9}{9.5}\selectfont
\setlength{\tabcolsep}{3pt}
\renewcommand{\arraystretch}{0.80}
\begin{tabular*}{\linewidth}{@{\extracolsep{\fill}}llrrrrr@{}}
\toprule
Task & Method & Success rate & Time (min) & LLM calls & Input tokens & Output tokens \\
\midrule
Pokémon & LLM-only & 9/10 & 5.15 & 21.6 & 594,776 & 1,357 \\
Pokémon & AttnRes-only & 1/10 & 0.53 & 0 & 0 & 0 \\
Pokémon & TabPFN 3.5-only & 0/10 & 0.33 & 0 & 0 & 0 \\
Pokémon & LLM+AttnRes & 8/10 & 4.26 & 8.8 & 53,314 & 4,405 \\
Pokémon & LLM+TabPFN 3.5 & 8/10 & 2.35 & 8.8 & 53,410 & 4,503 \\
\midrule
DoorKey & LLM-only & 10/10 & 10.53 & 68.7 & 361,117 & 1,145 \\
DoorKey & AttnRes-only & 0/10 & 0.11 & 0 & 0 & 0 \\
DoorKey & TabPFN 3.5-only & 0/10 & 0.30 & 0 & 0 & 0 \\
DoorKey & LLM+AttnRes & 10/10 & 3.83 & 12.3 & 146,499 & 2,173 \\
DoorKey & LLM+TabPFN 3.5 & 10/10 & 1.66 & 5.5 & 68,101 & 1,035 \\
\midrule
Catan & LLM-only & 10/10 & 19.51 & 56.6 & 1,891,458 & 6,380 \\
Catan & AttnRes-only & 1/10 & 10.94 & 0 & 0 & 0 \\
Catan & TabPFN 3.5-only & 1/10 & 9.81 & 0 & 0 & 0 \\
Catan & LLM+AttnRes & 10/10 & 7.80 & 26.9 & 78,234 & 4,928 \\
Catan & LLM+TabPFN 3.5 & 10/10 & 7.42 & 32.7 & 96,791 & 6,120 \\
\bottomrule
\end{tabular*}
\end{table}

In Pokémon, both collaborative agents win 8/10 battles versus 9/10
for LLM-only and cut mean LLM calls from 21.6 to 8.8 per battle.
Mean input tokens drop from 594,776 to 53,314 with AttnRes and 53,410
with TabPFN-3.5. Mean battle time falls from 5.15 minutes to 4.26
with AttnRes (down 17.3\%) and 2.35 with TabPFN-3.5 (down 54.4\%).

\input{tex/004_sts2_experiment}

%% file: tex/004_sts2_experiment.tex
\subsubsection{Slay the Spire 2: A Case Study}
\label{sec:sts2exp}

\paragraph{Task and decision allocation.}
We evaluate three agents on ten shared Act~1 seeds in Slay the Spire~2,
using the Silent at Ascension~0. Codex serves as System~2 and a frozen
TabPFN-3.5 combat policy as System~1. In the hybrid, Codex handles
strategic noncombat choices, PFN scores legal candidate actions for
ordinary card play and turn ending, and deterministic rules handle
potions and combat card selections. PFN-only uses the same combat
policy and rules, with rules also making noncombat choices; Codex-only
handles every decision (Table~\ref{tab:sts2exp-ownership}). Model weights
and the PFN context stay fixed. All Codex calls use
\texttt{gpt-6.1-sol} with \texttt{xhigh} reasoning. We report highest
floor reached, boss-defeat clear rate, tokens, and active execution
time. Appendix~\ref{sec:sts2exp-setup} details the candidate-action
scorer, demonstration context, and rules.

\begin{table}[htbp]
\centering
\small
\caption{Decision allocation in the three agents. Combat selections include discard, exhaust, and retrieval choices.}
\label{tab:sts2exp-ownership}
\begin{tabular}{lccc}
\toprule
Agent & Card play / end turn & Combat potions / selections & Noncombat choices \\
\midrule
PFN & PFN & Rules & Rules \\
Codex & Codex & Codex & Codex \\
Codex + PFN & PFN & Rules & Codex \\
\bottomrule
\end{tabular}
\end{table}

\paragraph{Progress and inference cost.}
The hybrid increases mean floor reached from 9.80 for PFN-only to
15.90, progressing further on nine of ten seeds
(Figure~\ref{fig:sts2exp-summary}; per-seed results in
Appendix~\ref{app:sts2-supplement}).
Relative to Codex-only, it reduces mean tokens from 5.742M to 1.447M
and active execution time from 119.18 to 28.44 minutes, reductions
of 74.8\% and 76.1\%. These results show better progress with
LLM-guided strategic decisions than with the same combat policy and
rule-based strategy, at lower inference cost than full Codex control.
Figure~\ref{fig:sts2exp-summary} compares progress through Act~1 and
inference costs. Appendix~\ref{app:sts2-supplement} reports the exact
means, floor standard deviations, and matched-seed observations.

\begin{figure}[!ht]
\centering
\includegraphics[width=\linewidth]{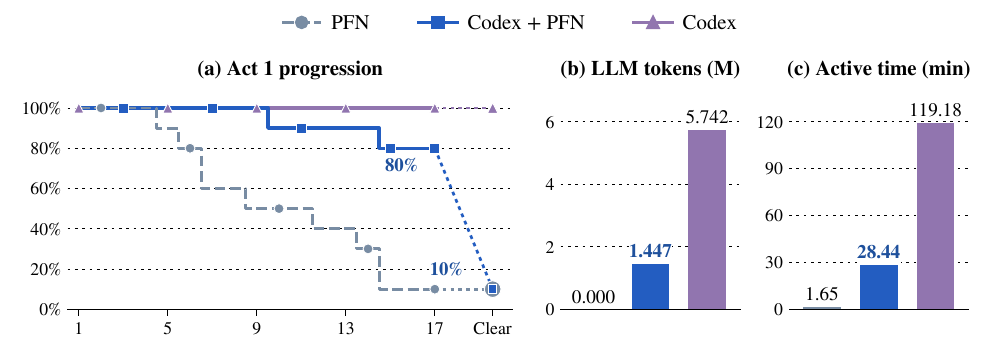}
\caption{Slay the Spire~2 on ten matched seeds. (a) Each step shows the fraction of runs that reached at least the indicated floor. The final points show the fraction that defeated the Act~1 boss. The hybrid reached floor~17 in eight runs but cleared the act only once, matching PFN's 10\% clear rate. (b, c) Mean LLM token use and active execution time per run.}
\label{fig:sts2exp-summary}
\end{figure}

\paragraph{Progress does not imply task completion.}
The hybrid clears Act~1 in only 10\% of runs, matching PFN-only and
falling far below Codex-only's 100\%. It loses seven of eight boss
encounters. All nine failed hybrid runs still hold usable potions
that the auxiliary rules do not cover, revealing a concrete harness
limitation. This observation does not isolate the cause of failure,
but it shows that the current fixed division leaves important combat
resources unused. Selective System~2 intervention in potion use or
card selection is a possible extension, rather than a capability
established by these experiments.

%% file: tex/002_related_work.tex
\section{Related Work}
\label{sec:related-work}

\paragraph{Language-guided policies and hierarchical control.}
Language-based agents must connect task-level decisions to actions grounded in their environments. ReAct interleaves reasoning and action using observations from interaction~\citep{yao2023react}. In robotics, SayCan combines language-based task relevance with skill value functions to select feasible behaviors~\citep{ahn2022saycan}, while Inner Monologue incorporates execution feedback into subsequent planning~\citep{huang2023inner}. A complementary approach specifies how actions should be executed: Code as Policies generates programs that compose perception and control APIs~\citep{liang2023code}, and VoxPoser constructs spatial value maps to guide motion planning~\citep{huang2023voxposer}. Hierarchical policies such as RT-H and HAMSTER introduce intermediate action representations between task instructions and control~\citep{belkhale2024rth,li2025hamster}. RoboDual, Hi Robot, and GR00T N1 further combine high-level guidance with learned executors~\citep{bu2024robodual,shi2025hirobot,nvidia2025groot}. In particular, Hi Robot decomposes open-ended instructions into instructions that a low-level policy can execute, illustrating how semantic interpretation and motor control can be assigned to different modules. Building on this established division, we focus on the acquisition and adaptation of the execution policy itself. A frozen TFM maps states to actions using behavioral examples as context; selecting and accumulating interaction experience changes this policy without parameter updates. The LLM supplies high-level guidance when needed, allowing the context-adaptive executor to handle frequent local decisions.

\paragraph{Tabular foundation models for sequential decision-making.}
Prior-data fitted networks amortize Bayesian prediction by pretraining on generated tasks~\citep{muller2022pfn,muller2025position}. TabPFN and TabICL use labeled examples as context to predict query samples without dataset-specific parameter updates~\citep{hollmann2023tabpfn,hollmann2025accurate,qu2025tabicl}. Subsequent work explores synthetic priors, real-data pretraining, architectural efficiency, and scaling~\citep{breejen2024tabforest,ma2025tabdpt,zhang2025mitra,qu2026tabiclv2}; MotherNet generates a predictor's weights from its context~\citep{muller2025mothernet}. Extending these capabilities to sequential decisions requires accounting for actions that affect future states and experience that changes through interaction. Several recent applications connect tabular prediction to this setting. ICR-RL uses frozen TabPFN as a regression oracle for $Q$-value estimation~\citep{schiff2026icrrl}, whereas TFM-S3 predicts candidate policy returns to guide robotic policy search~\citep{ou2026robot}. Other work uses TFMs to model negotiation opponents~\citep{shapira2026decisions} or support credit assignment for agent training~\citep{zhang2026t2spo}. Separately, pretraining on synthetic MDPs directly learns a prior for in-context control~\citep{zighem2026rlfm}. We reuse models pretrained for tabular prediction as direct action policies: state--action experience forms the context, and new states become prediction queries. Selecting and accumulating experience then updates the policy context, and the same executor can operate under high-level LLM guidance.

%% file: tex/005_conclusion.tex
\section{Conclusion}
\label{sec:conclusion}

We introduced TFM as Policy to support efficient sequential action through a frozen tabular foundation model. By representing states as features, actions as prediction targets, and behavioral trajectories as contextual examples, the framework acquires policies through in-context prediction, with goal or outcome conditioning where applicable. TabPFN-3.5 and TabICLv2 both execute closed-loop policies on Atari and Meta-World without task-specific weight updates. Adding interaction experience improves aggregate success for both models on their respective Meta-World subsets, with gains and regressions across Atari games.

Combining the TFM executor with an LLM planner extends this approach to dual-system collaboration: the LLM handles strategic decisions while the TFM selects local actions. Across four tasks, this division reduces LLM usage or execution time, with task-dependent performance trade-offs. DoorKey and Catan retain the observed LLM-only success rate, whereas Pok\'emon and Slay the Spire~2 expose remaining performance gaps. Together, these results establish behavioral context as a practical interface for policy acquisition, adaptation, and execution, while highlighting reliable experience selection and decision allocation as central challenges for effective collaboration.

%% file: tex/00x_appendix.tex
\setcounter{figure}{0}
\setcounter{table}{0}
\setcounter{equation}{0}
\renewcommand{\thefigure}{A\arabic{figure}}
\renewcommand{\thetable}{A\arabic{table}}
\renewcommand{\theequation}{A\arabic{equation}}
\renewcommand{\theHfigure}{appendix.\arabic{figure}}
\renewcommand{\theHtable}{appendix.\arabic{table}}
\renewcommand{\theHequation}{appendix.\arabic{equation}}

\section{Policy Acquisition and Adaptation Details}
\label{app:policy-details}
\label{app:additional-material}

\subsection{Atari}

\paragraph{Representation and actions.}
Both frozen classifiers use one ensemble member with model seed 42.
The input concatenates the current and previous 128-byte RAM
observations divided by 255 and appends the desired outcome
$c^\star=+1$. At the first decision the current observation fills both
positions. The policy selects the highest-probability action in the
action space configured for its PPO teacher.

\paragraph{Environment and seed schedules.}
Games use frame skipping of four, sticky-action probability
0.25~\citep{machado2018revisiting}, up to 30 initial no-op actions,
unclipped rewards, and no termination at life loss. The initial context
uses two PPO teacher episodes~\citep{schulman2017proximal} with seeds
1000 and 1001. The adapted setting collects ten consecutive autonomous
episodes with seeds 50000--50009. Both settings use seeds 51000--51009
for final evaluation. Every phase has a 20,000-decision cap.

\paragraph{Outcome labels and context updates.}
The first nonzero event in the 16-decision window starting at each
decision determines the label. A positive reward gives $+1$.
Otherwise a negative reward, life loss, or natural termination
gives $-1$. Event-free decisions are censored, except remaining
event-free teacher decisions in the final window at natural
termination, which receive label zero. Interrupted episodes are
censored. Labels and context updates are resolved after completed
episodes, including episodes that reach the decision cap.

All eligible teacher rows are deduplicated and retained in collection
order. Each model pools its autonomous rows over episodes, deduplicates
within that source, and uses deterministic round-robin selection across
outcome--action groups when the pool exceeds 2,000 rows. The next
episode uses the rebuilt context, with every scheduled update accepted.

\paragraph{Evaluation.}
The demonstration-only and adapted contexts are evaluated with no
updates. The evaluation reports the mean raw return and sample
standard deviation across the ten seeds for each game and setting.
ElevatorAction had no final evaluation and is excluded.

\subsection{Meta-World}
We evaluate continuous control on the 50 manipulation tasks in Meta-World~\citep{yu2020metaworld}, using the V3 environments from \texttt{metaworld} version 3.1.1. Each task has a separate demonstration
context and is evaluated independently through the MT1 interface. For both TabPFN-3.5~\citep{priorlabs2026tabpfn35} and
TabICLv2~\citep{qu2026tabiclv2}, each nonconstant action coordinate is
predicted by a separate frozen regressor configured with one ensemble
member.
The policy concatenates the current and previous 39-dimensional
goal-observable observations into 78 features, repeating the current
observation at the first decision. Appending the outcome condition gives
a 79-dimensional input. The four action coordinates control Cartesian
end-effector displacement and the gripper, with each coordinate clipped
to $[-1,1]$.

For each task, the MT1 benchmark initialized with seed 42 supplies 50 goal
variants. We collect one demonstration per goal using the corresponding
Meta-World scripted teacher and episode seeds 50000--50049. After removing
duplicate state--outcome--action rows, we construct a 128-row context using
outcome-balanced selection with sampling seed 7. Selection first reserves
16 randomly sampled teacher rows, then fills the remaining capacity by
round-robin traversal of shuffled outcome groups. All 128 selected rows
come from demonstrations.

We instantiate the outcome label using a state potential $\Phi(s)$,
defined as the scalar returned by the environment's reward evaluator
at state $s$ with a zero action. For a transition at time $t$, let
$h_t=\min(4,T_\tau-t)$ and
$\Delta_t=\Phi(s_{t+h_t})-\Phi(s_t)$. We assign $c_t=+1$ when
$\Delta_t>0.01$, $c_t=-1$ when $\Delta_t<-0.01$, and $c_t=0$ otherwise.
Windows shorter than four steps are labeled at natural termination;
incomplete windows at a time limit are excluded. At execution, the
desired outcome is fixed to $c^\star=+1$.

Evaluation uses one episode for each of the same 50 goal variants, with
separate reset seeds 51000--51049. Every episode ends at the first
simulator-reported success or after 500 control steps. A task's success
rate is the fraction of successful episodes, and the aggregate gives
equal weight to each task. This protocol measures performance on the
demonstration goal distribution under separate reset seeds. Evaluation
trajectories and feedback are excluded from context construction and
adaptation.

The demonstration-only context provides the acquisition baseline across
all 50 tasks. The adaptation summary includes each model's tasks below
50/50 at acquisition (23 for TabPFN-3.5 and 25 for TabICLv2). For each selected task, System~1 collects five
consecutive episodes using seeds 50000--50004, corresponding to the first
five benchmark goals. After each episode, we retain the original 128
demonstration rows in their original order and append up to 64 rows
selected from all accumulated autonomous experience. Autonomous rows are
deduplicated and sampled by round-robin traversal of shuffled outcome
groups with seed 7. The next episode uses this updated context. All five
updates are accepted according to the fixed schedule, and the final
context is evaluated on seeds 51000--51049. 

For each model, the comparison keeps the pretrained checkpoint, observation encoding,
outcome definition, and action interface fixed. It measures adaptation
through the addition of autonomous examples, increasing context size
from 128 to 192 rows. Each task contributes one sequential adaptation run.

\section{Dual-System Implementation Details}
\label{app:collaboration-details}

\subsection{Pokémon, DoorKey, and Catan}
Pokémon involves turn-based combat, DoorKey requires collecting a key
and unlocking a door, and Catan combines resource management with
strategic competition. For each task, all five configurations in
Table~\ref{tab:dual-system-results} use the same ten evaluation seeds.
We count successful episodes and average time, LLM calls, and input
and output tokens over all ten episodes, including failures. Input
token counts include cached tokens.

\paragraph{Comparison agents.}
We use a single LLM-only baseline per task in which the LLM selects
actions directly from the current state. AttnRes-only and TabPFN-3.5-only
use fixed demonstrations and an episode-level goal of winning the game
or completing the task, with no LLM calls. In LLM+AttnRes and
LLM+TabPFN-3.5, the LLM specifies an intermediate goal and the
corresponding executor selects local actions from the current state
and goal. The LLM revises the plan when the goal is reached or
execution stalls. Both executors keep their weights and in-context
demonstrations fixed throughout evaluation.

\subsection{Slay the Spire 2}
\label{sec:sts2exp-setup}

Deck construction, route selection, and shop purchases require reasoning about long-term resource allocation and card synergies. We assign these strategic decisions to System~2. Card play involves frequent local decisions based on the current hand and combat state, which we assign to System~1. The agent harness invokes Codex for routes, rewards, shops, rest sites, and events, including upgrades and card removal, and delegates ordinary card plays and turn-ending actions to PFN. The harness handles potion use and combat-internal card selections, such as discard and exhaust choices, with deterministic rules.

We compare this hybrid with two baselines. The PFN baseline uses the same combat policy and combat rules, with rules also handling noncombat choices. The Codex baseline invokes Codex for every decision, including potion use and card selection. Table~\ref{tab:sts2exp-ownership} summarizes the allocation of decisions.

The combat policy uses TabPFN v3.5~\citep{priorlabs2026tabpfn35} to score legal state--action pairs. Each candidate is encoded by $\xi(s,a)\in\mathbb R^{247}$. Its context $\mathcal C_{\mathrm{rank}}$ contains 2,500 demonstrated actions ($y=1$) and 2,500 sampled legal alternatives ($y=0$) from the training partition of AgenticSTS~\citep{alayalab2026agenticstsdata}. The policy selects
\begin{equation}
 a_t=\arg\max_{a\in\mathcal A(s_t)}
 p_\theta\bigl(y=1\mid\xi(s_t,a),\mathcal C_{\mathrm{rank}}\bigr).
 \label{eq:sts2exp-candidate-policy}
\end{equation}
Both the model weights and the context remain fixed during evaluation. The auxiliary rules use card properties, health, block, enemy intents, and fixed potion-effect estimates.

We evaluate all three methods on the same ten seeds in Act~1, using the Silent at Ascension~0. All Codex calls use \texttt{gpt-6.1-sol} with \texttt{xhigh} reasoning. We report the mean highest floor reached, the Act~1 clear rate (defeating the first-act boss), Codex token consumption, and active execution time. Token consumption and time are averaged over the ten runs.

\section{Supplementary Results and Failure Cases}
\label{app:supplementary-results}

\subsection{Atari Comparisons}
\label{app:atari-comparisons}

\begingroup
\footnotesize
\setlength{\tabcolsep}{2.5pt}
\begin{longtable}{@{}lrrrr@{}}
\caption{Atari mean raw return $\pm$ sample standard deviation across
ten matched evaluation seeds per game. $^\dagger$At least one
evaluation episode reached the 20,000-decision cap.}
\label{tab:atari-per-game}\\
\toprule
& \multicolumn{2}{c}{TabPFN-3.5} & \multicolumn{2}{c}{TabICLv2} \\
\cmidrule(lr){2-3}\cmidrule(l){4-5}
Game & Demo-only & After 10 ep. & Demo-only & After 10 ep. \\
\midrule
\endfirsthead
\caption[]{Atari evaluation returns (continued).}\\
\toprule
& \multicolumn{2}{c}{TabPFN-3.5} & \multicolumn{2}{c}{TabICLv2} \\
\cmidrule(lr){2-3}\cmidrule(l){4-5}
Game & Demo-only & After 10 ep. & Demo-only & After 10 ep. \\
\midrule
\endhead
\bottomrule
\endfoot
Alien & $953.0 \pm 276.3$ & $860.0 \pm 202.0$ & $333.0 \pm 132.7$ & $767.0 \pm 616.0$ \\
Amidar & $63.1 \pm 47.5$ & $65.7 \pm 8.1$ & $128.1 \pm 30.5$ & $86.0 \pm 28.2$ \\
Assault & $550.9 \pm 137.1$ & $554.1 \pm 140.0$ & $588.9 \pm 174.9$ & $696.8 \pm 123.9$ \\
Asterix & $805.0 \pm 466.9$ & $600.0 \pm 478.4$ & $795.0 \pm 583.8$ & $695.0 \pm 466.9$ \\
Asteroids & $1{,}987.0 \pm 774.1$ & $2{,}092.0 \pm 744.4$ & $1{,}373.0 \pm 317.4$ & $1{,}441.0 \pm 539.2$ \\
Atlantis$^\dagger$ & $437{,}170.0 \pm 263{,}161.0$ & $420{,}550.0 \pm 281{,}494.6$ & $316{,}370.0 \pm 299{,}583.9$ & $440{,}450.0 \pm 254{,}908.2$ \\
BankHeist & $1{,}134.0 \pm 11.7$ & $1{,}135.0 \pm 17.8$ & $1{,}104.0 \pm 15.1$ & $1{,}117.0 \pm 22.6$ \\
BattleZone & $4{,}000.0 \pm 3{,}055.1$ & $3{,}300.0 \pm 2{,}790.9$ & $5{,}900.0 \pm 4{,}724.6$ & $8{,}000.0 \pm 5{,}033.2$ \\
BeamRider & $751.2 \pm 138.5$ & $657.6 \pm 84.3$ & $698.0 \pm 190.5$ & $764.8 \pm 243.2$ \\
Berzerk & $504.0 \pm 98.6$ & $654.0 \pm 103.4$ & $545.0 \pm 160.6$ & $570.0 \pm 111.1$ \\
Bowling$^\dagger$ & $0.0 \pm 0.0$ & $0.0 \pm 0.0$ & $0.0 \pm 0.0$ & $0.0 \pm 0.0$ \\
Boxing & $89.0 \pm 3.8$ & $86.5 \pm 5.3$ & $89.7 \pm 5.3$ & $84.1 \pm 8.6$ \\
Breakout$^\dagger$ & $2.8 \pm 2.1$ & $0.8 \pm 0.6$ & $9.4 \pm 8.9$ & $14.8 \pm 12.1$ \\
Centipede & $2{,}329.9 \pm 821.4$ & $2{,}812.8 \pm 2{,}196.7$ & $2{,}868.9 \pm 824.7$ & $1{,}580.1 \pm 699.5$ \\
ChopperCommand & $1{,}230.0 \pm 362.2$ & $780.0 \pm 198.9$ & $3{,}400.0 \pm 1{,}701.0$ & $1{,}330.0 \pm 817.9$ \\
CrazyClimber & $71{,}680.0 \pm 27{,}196.2$ & $62{,}540.0 \pm 21{,}983.0$ & $68{,}530.0 \pm 29{,}073.7$ & $65{,}520.0 \pm 17{,}648.0$ \\
Defender$^\dagger$ & $0.0 \pm 0.0$ & $0.0 \pm 0.0$ & $0.0 \pm 0.0$ & $0.0 \pm 0.0$ \\
DemonAttack$^\dagger$ & $46.0 \pm 20.1$ & $46.0 \pm 27.6$ & $103.5 \pm 68.3$ & $228.5 \pm 167.0$ \\
DoubleDunk$^\dagger$ & $-1.0 \pm 2.4$ & $-1.2 \pm 1.7$ & $-1.6 \pm 1.3$ & $-2.4 \pm 3.0$ \\
Enduro & $38.7 \pm 10.5$ & $0.2 \pm 0.6$ & $23.0 \pm 10.5$ & $0.6 \pm 1.9$ \\
FishingDerby & $-82.6 \pm 17.7$ & $-76.6 \pm 6.7$ & $-81.6 \pm 3.8$ & $-93.8 \pm 6.2$ \\
Freeway & $21.2 \pm 1.5$ & $21.2 \pm 1.5$ & $21.2 \pm 1.5$ & $21.2 \pm 1.5$ \\
Frostbite$^\dagger$ & $480.0 \pm 481.8$ & $212.0 \pm 19.3$ & $1{,}239.0 \pm 821.9$ & $993.0 \pm 245.4$ \\
Gopher$^\dagger$ & $44.0 \pm 8.4$ & $50.0 \pm 10.5$ & $42.0 \pm 6.3$ & $72.0 \pm 43.4$ \\
Gravitar & $0.0 \pm 0.0$ & $0.0 \pm 0.0$ & $60.0 \pm 51.6$ & $0.0 \pm 0.0$ \\
Hero & $3{,}135.0 \pm 0.0$ & $3{,}010.0 \pm 0.0$ & $3{,}100.0 \pm 24.2$ & $2{,}499.0 \pm 1{,}238.2$ \\
IceHockey & $-17.0 \pm 3.2$ & $-8.4 \pm 3.1$ & $-18.4 \pm 1.6$ & $-28.0 \pm 0.0$ \\
Jamesbond & $100.0 \pm 33.3$ & $65.0 \pm 24.2$ & $105.0 \pm 28.4$ & $100.0 \pm 0.0$ \\
Kangaroo & $0.0 \pm 0.0$ & $0.0 \pm 0.0$ & $0.0 \pm 0.0$ & $0.0 \pm 0.0$ \\
Krull & $2{,}744.0 \pm 1{,}113.2$ & $656.0 \pm 1{,}640.4$ & $2{,}540.0 \pm 1{,}082.9$ & $667.0 \pm 1{,}241.6$ \\
KungFuMaster & $6{,}420.0 \pm 3{,}493.4$ & $6{,}660.0 \pm 1{,}775.9$ & $5{,}340.0 \pm 2{,}720.8$ & $2{,}120.0 \pm 595.9$ \\
MontezumaRevenge & $0.0 \pm 0.0$ & $0.0 \pm 0.0$ & $0.0 \pm 0.0$ & $0.0 \pm 0.0$ \\
MsPacman & $90.0 \pm 0.0$ & $90.0 \pm 0.0$ & $90.0 \pm 0.0$ & $90.0 \pm 0.0$ \\
NameThisGame & $1{,}648.0 \pm 686.3$ & $2{,}353.0 \pm 361.4$ & $1{,}852.0 \pm 796.7$ & $2{,}591.0 \pm 369.6$ \\
Phoenix & $272.0 \pm 41.3$ & $310.0 \pm 27.1$ & $250.0 \pm 31.6$ & $248.0 \pm 25.3$ \\
Pitfall$^\dagger$ & $-326.0 \pm 0.0$ & $-326.0 \pm 0.0$ & $-326.0 \pm 0.0$ & $-326.0 \pm 0.0$ \\
Pong & $-20.6 \pm 0.5$ & $-20.9 \pm 0.3$ & $-20.5 \pm 1.0$ & $-20.4 \pm 0.7$ \\
PrivateEye & $80.0 \pm 42.2$ & $100.0 \pm 0.0$ & $0.0 \pm 0.0$ & $0.0 \pm 0.0$ \\
Qbert & $5{,}457.5 \pm 3{,}873.6$ & $16{,}372.5 \pm 5{,}723.7$ & $5{,}740.0 \pm 3{,}517.5$ & $3{,}995.0 \pm 1{,}114.8$ \\
Riverraid & $2{,}670.0 \pm 408.7$ & $2{,}457.0 \pm 135.7$ & $2{,}801.0 \pm 328.6$ & $2{,}455.0 \pm 178.2$ \\
RoadRunner & $930.0 \pm 48.3$ & $930.0 \pm 48.3$ & $930.0 \pm 48.3$ & $930.0 \pm 48.3$ \\
Robotank & $8.6 \pm 2.7$ & $7.3 \pm 3.9$ & $6.1 \pm 2.2$ & $12.6 \pm 5.5$ \\
Seaquest & $1{,}816.0 \pm 18.4$ & $1{,}768.0 \pm 81.8$ & $1{,}792.0 \pm 21.5$ & $1{,}786.0 \pm 21.2$ \\
Skiing & $-8{,}984.1 \pm 15.0$ & $-8{,}984.1 \pm 15.0$ & $-8{,}984.1 \pm 15.0$ & $-8{,}984.1 \pm 15.0$ \\
Solaris$^\dagger$ & $64.0 \pm 98.3$ & $0.0 \pm 0.0$ & $80.0 \pm 150.8$ & $0.0 \pm 0.0$ \\
SpaceInvaders & $511.0 \pm 69.2$ & $465.5 \pm 112.1$ & $494.5 \pm 114.2$ & $357.0 \pm 118.5$ \\
StarGunner & $6{,}580.0 \pm 3{,}204.4$ & $5{,}020.0 \pm 2{,}542.4$ & $3{,}080.0 \pm 2{,}050.4$ & $3{,}080.0 \pm 1{,}379.9$ \\
Tennis & $-24.0 \pm 0.0$ & $-24.0 \pm 0.0$ & $-24.0 \pm 0.0$ & $-24.0 \pm 0.0$ \\
TimePilot & $1{,}470.0 \pm 1{,}394.5$ & $450.0 \pm 52.7$ & $620.0 \pm 63.2$ & $550.0 \pm 52.7$ \\
Tutankham$^\dagger$ & $0.0 \pm 0.0$ & $0.0 \pm 0.0$ & $0.0 \pm 0.0$ & $0.0 \pm 0.0$ \\
UpNDown$^\dagger$ & $167{,}509.0 \pm 30{,}757.3$ & $67{,}645.0 \pm 66{,}056.5$ & $177{,}886.0 \pm 23{,}613.1$ & $87{,}796.0 \pm 79{,}612.2$ \\
Venture & $0.0 \pm 0.0$ & $0.0 \pm 0.0$ & $0.0 \pm 0.0$ & $0.0 \pm 0.0$ \\
VideoPinball$^\dagger$ & $220.4 \pm 103.6$ & $0.0 \pm 0.0$ & $0.0 \pm 0.0$ & $0.0 \pm 0.0$ \\
WizardOfWor & $820.0 \pm 887.9$ & $80.0 \pm 168.7$ & $240.0 \pm 69.9$ & $60.0 \pm 51.6$ \\
YarsRevenge$^\dagger$ & $16{,}259.0 \pm 12{,}635.3$ & $4{,}858.7 \pm 1{,}765.1$ & $12{,}019.5 \pm 8{,}304.2$ & $17{,}145.0 \pm 11{,}619.2$ \\
Zaxxon & $0.0 \pm 0.0$ & $120.0 \pm 379.5$ & $0.0 \pm 0.0$ & $0.0 \pm 0.0$ \\
\end{longtable}
\endgroup

\subsection{Additional Observations on Context Adaptation}
\label{app:adaptation-observations}
\paragraph{Atari.}
Table~\ref{tab:atari-per-game} reports mean returns and sample standard
deviations for both models across all 56 matched Atari games.
The models show the same direction of change in 35 games, including
12 where both mean returns stay unchanged. At least one episode reaches
the decision cap in 14 games. Out of 560 evaluation episodes per setting
and model, the demonstration-only and adapted settings reach the cap
118 and 116 times for TabPFN-3.5 and 114 and 102 times for TabICLv2.

\paragraph{Meta-World.}
The median per-task change is $+3$ successes for TabPFN-3.5 and $0$
for TabICLv2, with ranges of $-44$ to $+31$ and $-26$ to $+25$,
respectively, on each model's subset. On Shelf-place, successes rise
from 1 to 32 with TabPFN-3.5 and fall from 34 to 8 with TabICLv2
(Table~\ref{tab:metaworld-adaptation-per-task}).
The positive query condition encodes a short-horizon increase in the
state potential; episode success measures completion of the manipulation
task. The two signals operate at different temporal scales, so local
progress labels alone do not establish the quality of an entire
trajectory. The observed gains and regressions motivate further study
of how outcome definitions and context composition affect execution.
The present comparison describes one adaptation sequence per task,
with variation measured across the 50 benchmark goals.

\begin{table}[htbp]
\centering
\caption{Per-task Meta-World adaptation results for each model's tasks
with fewer than 50 demonstration-only successes. Each panel lists its
tasks independently. Entries count successes out of 50 before and after
five adaptation episodes. $\Delta$ is the change in successes.}
\label{tab:metaworld-adaptation-per-task}
\small
\setlength{\tabcolsep}{3pt}
\begin{tabular*}{\linewidth}{@{\extracolsep{\fill}}lrrrlrrr@{}}
\toprule
\multicolumn{4}{c}{TabPFN-3.5 (23 tasks)} &
\multicolumn{4}{c}{TabICLv2 (25 tasks)} \\
\cmidrule(r){1-4}\cmidrule(l){5-8}
Task & Demo & After 5 & $\Delta$ & Task & Demo & After 5 & $\Delta$ \\
\midrule
Assembly & 0 & 0 & 0 & Assembly & 0 & 19 & $+19$ \\
Basketball & 0 & 0 & 0 & Basketball & 25 & 23 & $-2$ \\
Box-close & 31 & 29 & $-2$ & Bin-picking & 33 & 46 & $+13$ \\
Button-press-topdown & 27 & 40 & $+13$ & Box-close & 30 & 33 & $+3$ \\
Button-press-wall & 47 & 47 & 0 & Button-press-wall & 47 & 44 & $-3$ \\
Coffee-pull & 49 & 5 & $-44$ & Coffee-pull & 0 & 0 & 0 \\
Coffee-push & 48 & 47 & $-1$ & Coffee-push & 43 & 41 & $-2$ \\
Disassemble & 47 & 46 & $-1$ & Disassemble & 20 & 3 & $-17$ \\
Door-open & 36 & 47 & $+11$ & Faucet-open & 37 & 40 & $+3$ \\
Drawer-close & 48 & 42 & $-6$ & Hammer & 49 & 49 & 0 \\
Handle-pull & 48 & 50 & $+2$ & Hand-insert & 47 & 47 & 0 \\
Handle-pull-side & 47 & 50 & $+3$ & Handle-pull & 0 & 25 & $+25$ \\
Lever-pull & 40 & 45 & $+5$ & Handle-pull-side & 49 & 41 & $-8$ \\
Peg-insert-side & 1 & 9 & $+8$ & Lever-pull & 37 & 38 & $+1$ \\
Peg-unplug-side & 29 & 33 & $+4$ & Peg-insert-side & 0 & 0 & 0 \\
Pick-out-of-hole & 17 & 12 & $-5$ & Peg-unplug-side & 24 & 39 & $+15$ \\
Pick-place & 42 & 50 & $+8$ & Pick-out-of-hole & 11 & 23 & $+12$ \\
Pick-place-wall & 7 & 30 & $+23$ & Pick-place & 48 & 39 & $-9$ \\
Push & 30 & 33 & $+3$ & Pick-place-wall & 10 & 31 & $+21$ \\
Push-back & 32 & 44 & $+12$ & Push & 34 & 32 & $-2$ \\
Shelf-place & 1 & 32 & $+31$ & Push-back & 32 & 34 & $+2$ \\
Soccer & 30 & 30 & 0 & Shelf-place & 34 & 8 & $-26$ \\
Stick-pull & 30 & 34 & $+4$ & Soccer & 16 & 27 & $+11$ \\
 &  &  &  & Stick-pull & 46 & 49 & $+3$ \\
 &  &  &  & Sweep-into & 45 & 39 & $-6$ \\
\midrule
Total & 687 & 755 & $+68$ & Total & 717 & 770 & $+53$ \\
\multicolumn{4}{@{}l}{13 improved, 6 declined, 4 unchanged} &
\multicolumn{4}{l@{}}{12 improved, 9 declined, 4 unchanged} \\
\bottomrule
\end{tabular*}
\end{table}

\FloatBarrier
\subsection{Slay the Spire 2 Results and Combat Limitations}
\label{app:sts2-supplement}
\begin{figure}[htbp]
\centering
\includegraphics[width=\linewidth]{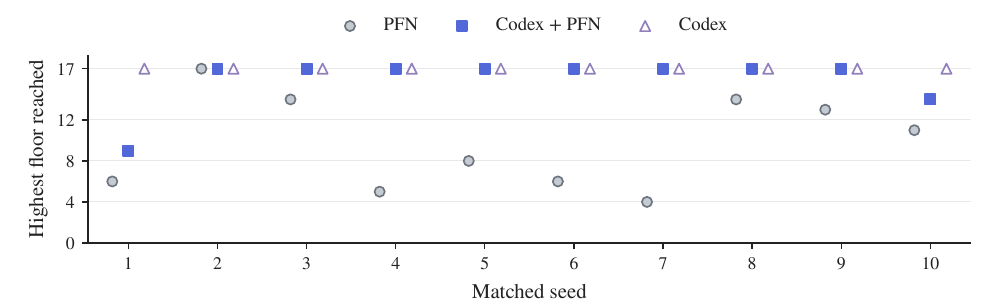}
\caption{Highest floor reached on ten matched Act~1 seeds. Horizontal offsets separate methods within each categorical seed; floor 17 does not imply successful Act~1 completion.}
\label{fig:sts2exp-progress}
\end{figure}

Table~\ref{tab:sts2exp-results} reports the numerical results summarized in
Figure~\ref{fig:sts2exp-summary}. Figure~\ref{fig:sts2exp-progress} shows
highest floor reached for each matched seed. The hybrid progresses further
than PFN-only on nine seeds and ties on one. Reaching floor 17 does not
establish that the boss was defeated; clear rates are reported separately
in the table. The available per-seed floor observations do not identify
all individual clear outcomes.

\begin{table}[htbp]
\centering
\small
\caption{Act~1 results on ten shared seeds. Floor reached is reported as mean $\pm$ standard deviation; token consumption and active execution time are averaged per run.}
\label{tab:sts2exp-results}
\begin{tabular}{lrrrr}
\toprule
Agent & Floor reached & Clear rate (\%) & Tokens (M) & Time (min) \\
\midrule
PFN & $9.80 \pm 4.57$ & 10 & 0.000 & 1.65 \\
Codex & $17.00 \pm 0.00$ & 100 & 5.742 & 119.18 \\
Codex + PFN & $15.90 \pm 2.60$ & 10 & 1.447 & 28.44 \\
\bottomrule
\end{tabular}
\end{table}

Boss combat remains the main weakness of the hybrid. Its Act~1 clear rate is 10\%, the same as PFN alone, compared with 100\% for Codex; it loses seven of its eight boss encounters. Inspection of the final observations before defeat shows that all nine failed hybrid runs still held usable potions that the auxiliary rules did not cover. These unused resources indicate a concrete limitation of the current harness.

Potion timing and discard selection may also require reasoning about card combinations and subsequent turns. Fixed priorities can miss opportunities to preserve a useful combination, trigger a discard effect, or save a potion for a critical turn. This suggests that some combat decisions would benefit from selective System~2 intervention. A more flexible harness could retain PFN for ordinary card play while directing such decisions to Codex, extending the same division of strategic reasoning and local execution to combat.

\FloatBarrier